%% file: main.tex
\PassOptionsToPackage{table,dvipsnames}{xcolor}
\documentclass[]{styles/selfevolagent}
\usepackage{microtype}
\usepackage{amsfonts}
\usepackage{amssymb}
\usepackage{xcolor}
\definecolor{lavender}{RGB}{162, 185, 250}
\definecolor{softlavender}{RGB}{216, 226, 251}
\definecolor{selfevolagent}{RGB}{117, 150, 248}
\usepackage{graphicx}
\graphicspath{{figures/}}
\usepackage{booktabs}
\usepackage{wrapfig}
\usepackage{siunitx}
\usepackage{float}
\usepackage{amsmath}
\usepackage{amsthm}
\usepackage{subcaption}
\usepackage{makecell}
\usepackage{algpseudocode}
\usepackage{algorithm}
\theoremstyle{plain}

\theoremstyle{definition}

\theoremstyle{remark}

\usepackage{enumitem}
\usepackage{pifont}
\usepackage[edges]{forest}
\usetikzlibrary{arrows.meta}
\usepackage{tikz}
\usepackage{graphicx}     %
\usepackage{booktabs}     %
\usepackage{enumitem}     %
\usepackage[most]{tcolorbox} %
\usepackage{fontawesome5}
\usepackage{booktabs}
\usepackage{url}
\usepackage{wrapfig}
\usepackage{longtable}
\usepackage{tabularx}
\usepackage{booktabs}
\usepackage{graphicx}
\usepackage{multirow}
\usepackage[table]{xcolor}
\usetikzlibrary{
  positioning,
  calc,
  shapes.symbols,
  shapes.geometric,
  shapes.misc
}
\usepackage[T1]{fontenc}
\definecolor{selfevolagent_dark}{HTML}{1B42E0}
\definecolor{selfevolagent_light}{HTML}{5276F6}
\definecolor{selfevolagent_lighter}{HTML}{EDF1FA}
\hypersetup{linkcolor=red}

\usepackage{booktabs}
\usepackage[table]{xcolor}
\usepackage[most]{tcolorbox}

\definecolor{rowlight}{RGB}{238, 240, 252}
\definecolor{rowdeep}{RGB}{216, 220, 248}

\newtcolorbox{takeawaybox}{
  colback=rowlight,
  colframe=blue!45!black,
  boxrule=0.5pt,
  arc=2pt,
  left=5pt,
  right=5pt,
  top=4pt,
  bottom=4pt,
  boxsep=1pt,
  before skip=6pt,
  after skip=6pt
}

\usepackage{listings}
\usepackage{xcolor}

\definecolor{codebg}{RGB}{245,245,245}
\definecolor{codecomment}{RGB}{0,128,0}
\definecolor{codekeyword}{RGB}{220,20,60}

\lstdefinestyle{pytorchstyle}{
    backgroundcolor=\color{codebg},
    commentstyle=\color{codecomment},
    keywordstyle=\color{codekeyword},
    numberstyle=\tiny\color{gray},
    basicstyle=\ttfamily\footnotesize,
    breaklines=true,
    keepspaces=true,
    numbers=left,
    numbersep=5pt,
    showspaces=false,
    showstringspaces=false,
    tabsize=4,
    language=Python
}

\usepackage{xltabular}
\usepackage{booktabs}
\usepackage{caption}
\usepackage{fontawesome5}
\usepackage{booktabs}
\usepackage{url}
\usepackage{wrapfig}
\usepackage{longtable}
\usepackage{tabularx}
\usepackage{etoc}

\newcommand{\ghlink}[1]{\faIcon{github}\,\href{#1}{GitHub}}
\newcommand{\weblink}[1]{\faIcon{globe}\,\href{#1}{Website}}

\definecolor{rootcolor}{RGB}{27, 66, 224}
\definecolor{catcolor}{RGB}{82, 118, 246}
\definecolor{subcatcolor}{RGB}{145, 172, 250}
\definecolor{papercolor}{RGB}{237, 241, 250}

\newcommand{\figref}[1]{Fig.~\ref{#1}}

\newcommand{\secref}[1]{Sec.~\ref{#1}}

\newcommand{\tabref}[1]{Table~\ref{#1}}

\title{\centering\textcolor{selfevolagent_dark}{\shortstack[c]{\texorpdfstring{\raisebox{-0.045em}{\includegraphics[height=0.82em]{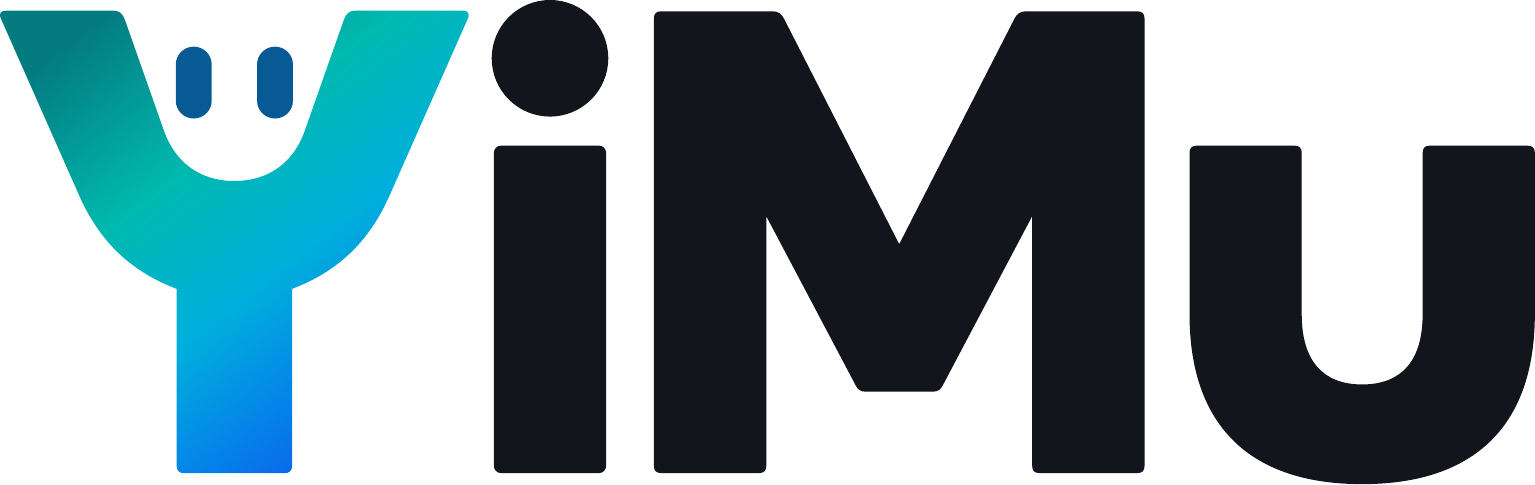}}\kern0.055em}{YiMu}: Direct Your Avatar\\[.12em]in Real Time with Versatile Control}}}
\renewcommand{\authorlist}{{\centering\normalfont\bfseries\fontsize{11pt}{13pt}\selectfont\color{black}YiMu Team\par}}

\abstract{
\input{sections/1_abstract}
}

\appto{\authorlist}{%
  \par\vspace{0.72em}%
  \begingroup
  \centering\rmfamily\bfseries\fontsize{9pt}{11pt}\selectfont
  \hypersetup{hidelinks}\color{black}%
  \mbox{\href{https://github.com/YiMu-VidGen/YiMu}{%
    \raisebox{-0.14em}{\includegraphics[height=0.95em]{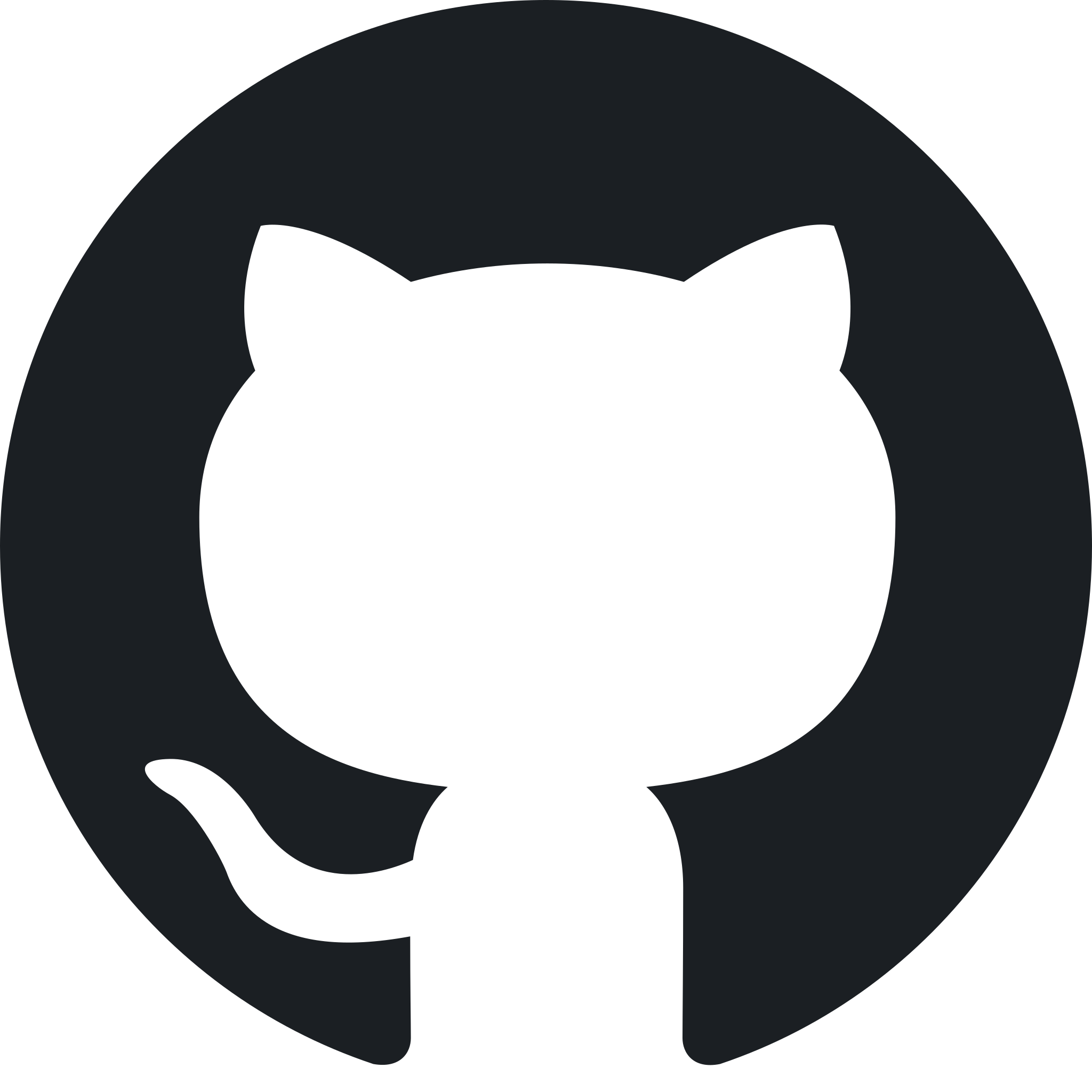}}\hspace{0.35em}GitHub}}%
  \hspace{1.65em}%
  \mbox{\href{https://huggingface.co/YiMu-VidGen/YiMu-v1}{%
    \raisebox{-0.16em}{\includegraphics[height=1em]{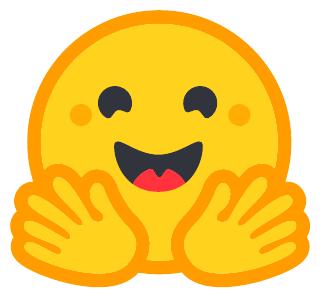}}\hspace{0.35em}Hugging Face}}%
  \hspace{1.65em}%
  \mbox{\href{https://yimu-vidgen.github.io/v1/}{%
    \raisebox{-0.095em}{\resizebox{!}{0.86em}{\faIcon{home}}}\hspace{0.35em}Homepage}}\par
  \endgroup
}

\begin{document}

\vspace*{-1em}
\maketitle

\input{sections/body}

\clearpage
\bibliographystyle{bib/plainnat}
\bibliography{bib/citation}
\clearpage
\appendix

\input{sections/appendix}

\end{document}

%% file: sections/1_abstract.tex
Interactive video generation requires models to respond to a sequence of control signals while maintaining temporal coherence. Recent advances in multimodal conditioning and real-time generation have enabled applications ranging from digital human assistants to interactive video editing and film production.
We introduce \textbf{YiMu}, a family of models for interactive video generation. The first model in the series, \textbf{YiMu~v1}, focuses on real-time audiovisual avatar generation. Given a reference image, a voice reference, and a stream of text instructions, YiMu~v1 jointly generates synchronized speech and video. Users can select the avatar's timbre, direct its speech and body movements, specify how it interacts with objects, and edit the scene during generation.
We adapt the bidirectional MiniMax-H3 backbone to causal autoregressive generation through two stages of teacher forcing, first on general videos and then on avatar videos with time-aligned annotations for speech, actions, and edits. We use causal ODE distillation for few-step generation and apply windowed
distribution matching distillation
over long rollouts to reduce error accumulation and narrow the gap between training and inference.
Experiments on minute-long interactive scenarios demonstrate competitive visual quality, audiovisual synchronization, and instruction following. With parallel execution and low-precision inference, YiMu~v1 streams $768$p video at $24$~fps with a TTFT of $900$~ms.
We plan to extend the YiMu family to camera- and action-controlled streaming video generation models.

%% file: sections/body.tex
\definecolor{avatarInk}{HTML}{1B3042}
\definecolor{avatarRule}{HTML}{5B7389}
\definecolor{avatarBlue}{HTML}{335889}
\definecolor{avatarTeal}{HTML}{0A706B}
\definecolor{avatarDeep}{HTML}{095C59}
\definecolor{avatarTint}{HTML}{E6F4F1}
\definecolor{avatarRust}{HTML}{904624}
\newcommand{\avatarTableStyle}{%
  \hypersetup{citecolor=avatarBlue}%
  \arrayrulecolor{avatarRule}%
  \setlength{\heavyrulewidth}{0.76pt}%
  \setlength{\lightrulewidth}{0.45pt}%
  \setlength{\cmidrulewidth}{0.35pt}%
}
\AtBeginEnvironment{table}{\avatarTableStyle}
\AtBeginEnvironment{table*}{\avatarTableStyle}
\AtBeginEnvironment{tabular}{\ifdim\baselineskip>0pt\color{avatarInk}\fi}
\AtBeginEnvironment{tabular*}{\color{avatarInk}}
\AtEndEnvironment{table}{\arrayrulecolor{black}}
\AtEndEnvironment{table*}{\arrayrulecolor{black}}

\begingroup
\setlength{\intextsep}{20pt}
\begin{figure}[H]
    \centering
    \includegraphics[width=\linewidth]{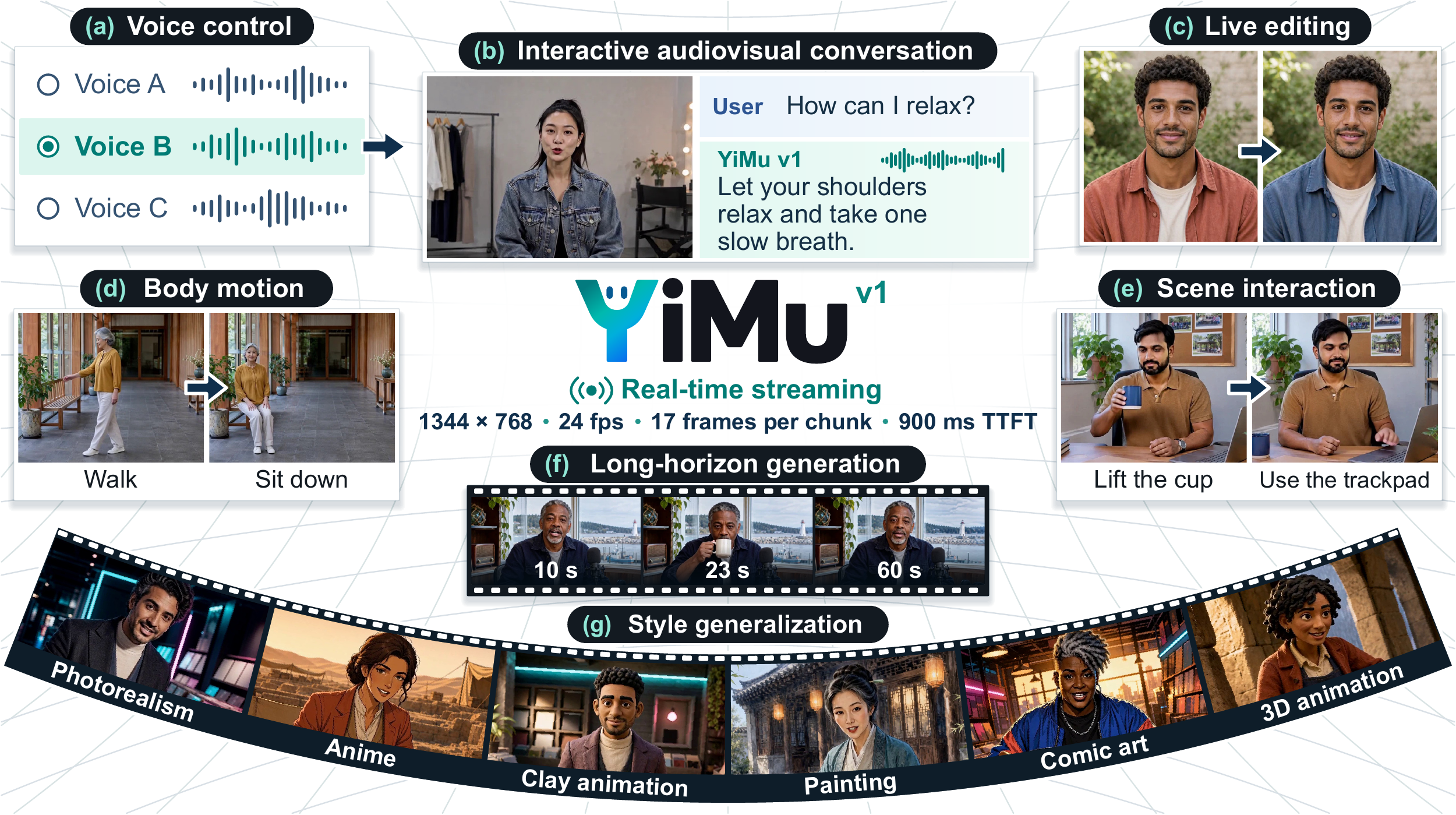}
    \captionsetup{skip=4pt,font=small,justification=centering}
    \caption{Real-time avatar control with YiMu~v1.}
    \label{fig:avatar-teaser}
\end{figure}
\endgroup
\clearpage

\input{sections/2_introduction}
\input{sections/4_data}
\input{sections/5_method}
\input{sections/7_experiments}
\input{sections/6_conclusion}

%% file: sections/2_introduction.tex
\section{Introduction}
\label{sec:intro}

Diffusion models~\citep{sohl2015deep,ho2020denoising} formulate image generation as a sequence of denoising steps that progressively transform Gaussian noise into an image. Latent diffusion models~\citep{rombach2022high} reduce the computational cost of high-resolution image synthesis by performing these steps in a compressed latent space. Early video diffusion models extended image diffusion architectures with temporal layers to capture motion across frames~\citep{ho2022video,blattmann2023align}. Building on diffusion transformers~\citep{peebles2023scalable}, large-scale text-to-video models such as Wan~\citep{wan2025wan} use self-attention~\citep{vaswani2017attention} to jointly model spatial and temporal dependencies in video latents. Visual conditioning provides finer control over motion and appearance. For example, pose sequences can guide body motion~\citep{wang2026lisa}, while structured editing instructions can associate individual attributes with different reference images~\citep{liu2026rebind}.

Many video diffusion transformers use bidirectional attention to denoise all frames of a clip jointly. This formulation allows each frame to attend to the entire sequence, but delays the delivery of the first frame and limits the incorporation of new instructions during generation. Causal video generation addresses these limitations by generating successive chunks conditioned on the preceding video history. Diffusion Forcing~\citep{chen2024diffusion} supports autoregressive generation by assigning different noise levels to individual tokens. CausVid~\citep{yin2025slow,zhu2026causal} distills a bidirectional video diffusion model into a few-step causal generator for real-time streaming. In interactive settings, the conditioning signal can change at each step. For example, EgoCS-400K~\citep{guo2026egocs} pairs first-person gameplay video with time-aligned player inputs for action-conditioned video prediction.

Long-horizon interactive generation~\citep{chen2026past,zhang2026tinyhistory} further requires temporal consistency under changing conditions. Training on ground-truth histories introduces a distribution shift at inference, when the model conditions on its own predictions. Self Forcing~\citep{huang2026self} reduces this discrepancy through autoregressive training on generated histories. LongLive~\citep{yang2025longlive} extends training to long rollouts and refreshes the attention cache at prompt transitions. Mix Forcing~\citep{gao2026mix} distinguishes persistent scene descriptions from chunk-specific instructions. Full-duplex models such as Wan-Streamer~\citep{huang2026wan,huang2026video} and Duo~\citep{huang2026wan,cao2026duo} further support continuous user input during audiovisual generation.

\begin{table}[!t]
    \centering
    \captionsetup{skip=4pt,font=small,justification=centering}
    \caption{Capability comparison with representative avatar models.}
    \label{tab:avatar-capabilities}
    \colorlet{avatarYes}{avatarTeal}
    \colorlet{avatarNo}{avatarRust}
    \newcommand{\avyes}{\textcolor{avatarYes}{\ding{51}}}
    \newcommand{\avno}{\textcolor{avatarNo}{\ding{55}}}
    \newcommand{\avours}{\textcolor{avatarDeep}{\ding{52}}}
    \newcommand{\avhead}[1]{{\bfseries\renewcommand{\arraystretch}{0.98}\begin{tabular}[c]{@{}c@{}}#1\end{tabular}}}
    \setlength{\tabcolsep}{2.4pt}
    \renewcommand{\arraystretch}{1.15}
    \small
    \begin{tabular*}{\linewidth}{@{\extracolsep{\fill}}lccccccc>{\columncolor{avatarTint}}c@{}}
    \toprule
    \avhead{Capability} & \avhead{Hallo2} & \avhead{Live\\Avatar} & \avhead{Omni\\Avatar} & \avhead{Interactive\\Avatar} & \avhead{OmniMate} & \avhead{Vidu S3-\\Avatar} & \avhead{SenseNova-\\Realita} & \textcolor{avatarDeep}{\avhead{YiMu~v1\\(Ours)}} \\
    \midrule
    Long video          & \avyes & \avyes & \avyes & \avyes & \avyes & \avyes & \avyes & \avours \\
    Live interaction    & \avno  & \avyes & \avno  & \avyes & \avyes & \avyes & \avyes & \avours \\
    Joint audio--video  & \avno  & \avno  & \avno  & \avno  & \avyes & \avno  & \avyes & \avours \\
    Body actions        & \avno  & \avno  & \avyes & \avyes & \avyes & \avyes & \avyes & \avours \\
    Scene interaction   & \avno  & \avno  & \avyes & \avyes & \avno  & \avyes & \avyes & \avours \\
    Live editing        & \avno  & \avno  & \avno  & \avno  & \avno  & \avyes & \avno  & \avours \\
    Voice control       & \avno  & \avno  & \avno  & \avyes  & \avyes & \avno  & \avyes & \avours \\
    \bottomrule
    \end{tabular*}
    \par\medskip
    \begin{minipage}{\linewidth}
    \footnotesize
    \textit{Long video} denotes continuous generation across multiple windows. \textit{Live interaction} requires new user input during generation. Joint generation produces both speech and video. \textit{Body actions} are requested movements beyond facial animation. \textit{Scene interaction} involves using an object. \textit{Live editing} changes an object's presence, an attribute, or the background during generation. \textit{Voice control }uses a voice reference to set the timbre of new speech.
    \end{minipage}
\end{table}

In avatar generation, audio-driven methods condition facial motion on a speech signal to support long-form animation of a reference image~\citep{cui2025hallo2} and real-time streaming~\citep{huang2026live,liu2026guideme}. Additional text and visual conditions extend control to body movements and object manipulation~\citep{gan2025omniavatar,song2026interactiveavatar}, interaction with newly introduced objects~\citep{huang2026flowact}, and online changes to clothing and backgrounds~\citep{zhang2026vidu,pham2026uniavc}. These methods rely on externally supplied speech to drive video synthesis.

Joint audiovisual generation, reviewed by \citep{phamunifying}, treats both audio and video as outputs. OmniForcing~\citep{su2026omniforcing} generates synchronized speech and video within a shared causal framework. More generally, cross-stream attention can facilitate temporal synchronization across jointly generated signals~\citep{wang2026synctrack}. Recent work extends joint generation to longer sequences~\citep{gan2026taomate,zhu2026omni} and incorporates reference-based voice control alongside motion instructions~\citep{song2026omnimate,opensensenova2026realita}. As summarized in Table~\ref{tab:avatar-capabilities}, support for live visual editing remains limited among systems that jointly generate speech and video. Integrating these capabilities requires the model to preserve the speaker's identity and vocal timbre across successive instructions while updating the avatar's actions and the state of the scene.

We introduce \textbf{YiMu}, a family of models for interactive video generation. In this report, we present \textbf{YiMu~v1}, the first model in the series. It unifies speech generation, timbre control, motion control, scene interaction, and live editing in a real-time audiovisual avatar. A reference image specifies the avatar's appearance, and a voice reference specifies the speaker's timbre. At each chunk boundary, the model accepts a text instruction specifying any combination of speech, actions, and visual edits, and jointly generates 17 video frames and the corresponding audio.

We adapt the bidirectional MiniMax-H3 backbone~\citep{h3modelcard} to causal generation in two stages. We first train on general videos to initialize autoregressive generation. We then adapt the model to avatar generation using both recorded and synthetic videos with time-aligned annotations for speech, actions, and visual edits. A shared attention mask allows bidirectional interaction between audio and video within each chunk while enforcing causality across chunks. We initialize the few-step generator using causal ODE trajectories and apply projected distribution matching~\citep{wang2026pdmd,yin2024one,yin2024improved} to successive windows of long student rollouts. The student retains its generated context across windows, while the teacher processes each window independently.

With four denoising steps per chunk, YiMu~v1 streams 768p video at 24~fps with a TTFT of $900$ ms. We evaluate instruction following over minute-long interactions and present qualitative results for object addition, removal, recoloring, and replacement in Section~\ref{sec:experiments}.

%% file: sections/4_data.tex
\section{Data}
\label{sec:data}

\subsection{Data Sources}
\label{sec:h3-sources}

Our source pool covers general scenes, human motion, speech, and face-to-face conversation (Table~\ref{tab:h3-data}). We supplement recorded footage with synthetic clips of speaking avatars. For visual edits, we retain the footage before and after each change to capture its effect on the scene.

\begin{table}[htbp]
    \centering
    \captionsetup{skip=4pt,font=small,justification=centering}
    \caption{\textbf{Video sources grouped by content.}}
    \label{tab:h3-data}
    \small
    \setlength{\tabcolsep}{0pt}
    \renewcommand{\arraystretch}{1.12}
    \begin{tabular}{@{}p{0.26\linewidth}@{\hspace{0.02\linewidth}}>{\raggedright\arraybackslash}p{0.72\linewidth}@{}}
        \toprule
        \textbf{Content} & \textbf{Sources} \\
        \midrule
        General scenes & SMD, UltraVideo~\citep{xue2025ultravideo} \\
        Everyday activities & VidGen-1M~\citep{tan2024vidgen}, OpenHumanVid~\citep{li2025openhumanvid} \\
        Facial detail & HDTF~\citep{zhang2021flow}, VFHQ~\citep{xie2022vfhq} \\
        Audiovisual speech & AVSpeech~\citep{ephrat2018looking}, TalkVid~\citep{chen2026talkvid} \\
        Dyadic conversation & RealTalk~\citep{geng2023affective}, Seamless Interaction~\citep{agrawal2025seamless} \\
        \bottomrule
    \end{tabular}
\end{table}

\subsection{Clip Selection and Annotation}
\label{sec:h3-filtering}

\begin{figure}[!ht]
    \centering
    \includegraphics[width=\linewidth]{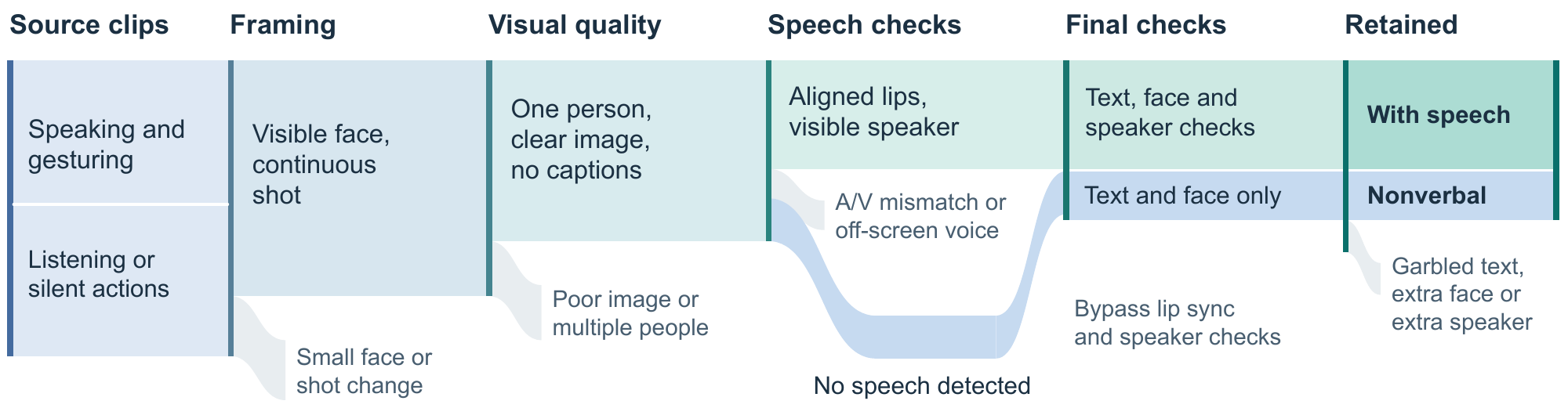}
    \caption{\textbf{Filtering clips with visual edits.} Gray branches indicate discarded clips. The lower path retains nonverbal actions.}
    \label{fig:h3-data}
\end{figure}

We select continuous shots with a clearly visible subject and remove clips with distracting overlays. When speech is present, we check that the speaker is on screen and that lip movements match the audio. This allows us to retain silent gestures and listening responses (\figref{fig:h3-data}).

We process videos in parallel and review sampled clips alongside their audio and filter outputs to check for selection errors across sources.

\begin{figure}[!ht]
    \centering
    \includegraphics[width=\linewidth]{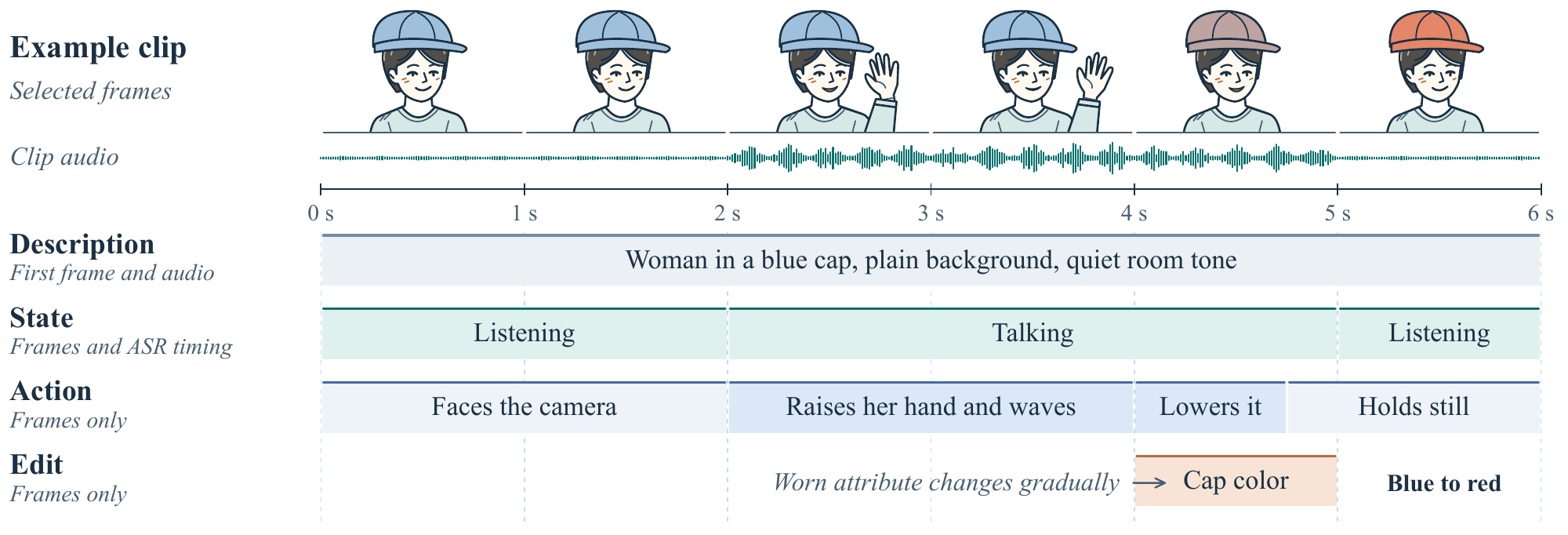}
    \captionsetup{skip=4pt,font=small,justification=centering}
    \caption{\textbf{Four annotation streams for a single clip.} State, action, and edit intervals have independent boundaries.}
    \label{fig:h3-annotation}
\end{figure}

\paragraph{Four-stream annotation.}
\label{sec:h3-annotation}
We describe the initial scene and background audio, then annotate the subject's state, physical actions, and visual edits on a shared timeline. These annotations can overlap. In \figref{fig:h3-annotation}, the speaker waves as her cap changes color. We use these intervals to construct the chunk-level instructions in \secref{sec:h3-adaptation}.

\begin{samepage}
\subsection{Voice References}
\label{sec:h3-voice-references}

\paragraph{Training.}
Given a short speech segment from a training clip and its transcript, \texttt{dots.tts}~\citep{lian2026dots} synthesizes a fixed sentence in the speaker's voice. The resulting voice reference preserves the speaker's timbre without revealing the target speech.

\paragraph{Inference.}
We use \texttt{dots.tts} to construct a separate pool of voice references.
We pair each reference image with a voice reference based on age group and gender.
We estimate these attributes using GPT-6.1 Sol~\citep{openai2026gpt61sol} for images and Qwen3.8-Omni-Flash~\citep{team2026qwen3} for audio.
\end{samepage}

%% file: sections/5_method.tex
\section{Method}
\label{sec:method}

\begin{figure}[htbp]
    \centering
    \includegraphics[width=\linewidth]{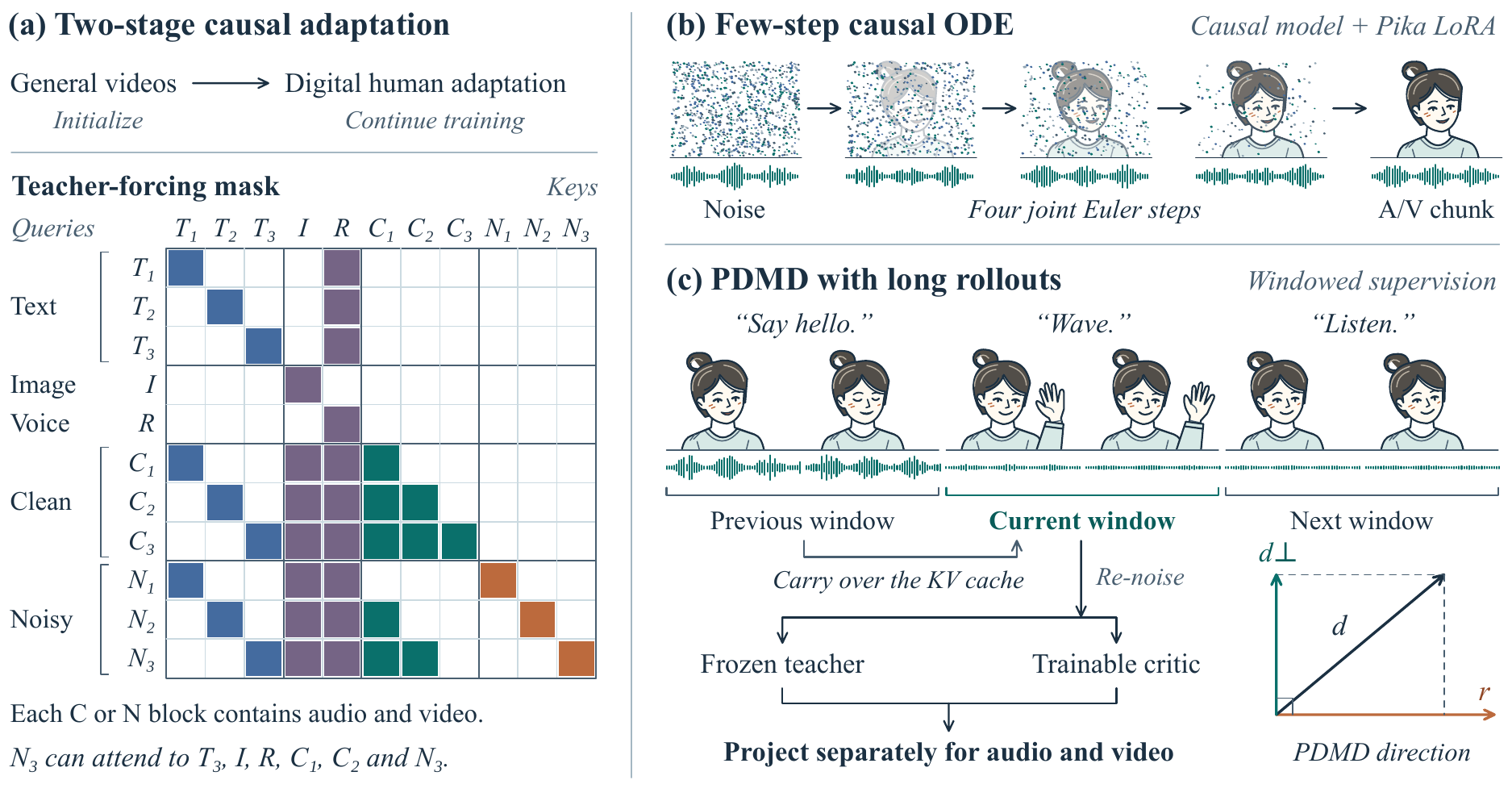}
    \caption{\textbf{YiMu~v1 training and sampling.}
    (a) Both adaptation stages use the same attention mask. Colored cells indicate visible keys for each query. The noisy third chunk can read the first two clean chunks, but its own clean counterpart is hidden.
    (b) The causal ODE sampler commits each completed audio--video chunk to the cache.
    (c) During long rollouts, the cache slides across scoring windows. We project the critic--teacher difference separately for video and audio.}
    \label{fig:h3-method}
\end{figure}

YiMu~v1 generates speech and video jointly, one chunk at a time. The reference image and voice reference remain fixed throughout a session, while a new text instruction can arrive at each chunk boundary. As shown in \figref{fig:h3-method}, we first adapt the bidirectional MiniMax-H3 backbone~\citep{h3modelcard} to this causal setting with teacher forcing~\citep{williams1989learning,zhu2026causal}. We then equip the model with a few-step sampler and train it on its own long rollouts to account for errors in the generated history.

\subsection{Two-Stage Causal Adaptation with Multimodal Conditioning}
\label{sec:h3-adaptation}

We first train the model to generate successive chunks of general video. We then continue training on the avatar data described in \secref{sec:data}. At this stage, the model learns to follow instructions for speech, physical actions, and visual edits while preserving the reference identity and voice. Both stages use the same chunk representation and training objective.

\paragraph{Aligned audio and video.}
Let $C_i=(a_i,v_i)$ denote the clean audio and video latents of chunk $i$, and let $T_i$ denote its text instruction. Each chunk spans 17 frames at 24 fps, corresponding to five video latent frames. At 40 audio latents per second, the same interval spans a noninteger number of audio latents. We therefore place boundary $i$ at $b_i=\mathrm{round}(40\cdot17i/24)$ and assign audio indices $[b_{i-1},b_i)$ to chunk $i$. This gives 28 or 29 audio latents per chunk without accumulating rounding error.

\paragraph{Parallel teacher forcing.}
For a window of $n$ chunks, we pack the instructions $T_{1:n}$, reference image tokens $I$, voice reference latents $R$, clean chunks $C_{1:n}$, and noisy copies $N_{1:n}$ into one sequence. Each reference attends only to itself, and $T_i$ attends to itself and $R$. The visible keys for the two audio--video queries are
\begin{equation}
\begin{aligned}
\mathcal{K}(C_i) &= \{T_i,I,R\} \cup \{C_j: j\leq i\},\\
\mathcal{K}(N_i) &= \{T_i,I,R,N_i\} \cup \{C_j: j<i\}.
\end{aligned}
\label{eq:h3-mask}
\end{equation}
Audio and video tokens attend freely to one another within a chunk. The strict inequality for $N_i$ prevents access to the clean target, and the isolation of the references prevents future instructions from reaching earlier chunks. We can thus supervise every noisy chunk in one forward pass.

\paragraph{Joint flow matching.}
We train with flow matching~\citep{lipman2022flow} and apply the time shift of \citep{esser2024scaling} separately to each modality. We draw a shared noise level $u\sim\mathcal{U}(0,1)$ for the window and set $\sigma_m=s_m u/(1+(s_m-1)u)$ with a separate shift parameter $s_m$ for each modality. For modality $m\in\{v,a\}$, we form $N^m=(1-\sigma_m)C^m+\sigma_m\epsilon^m$ with independent Gaussian noise. The model predicts the velocity from noise to data. We average the squared error over all noisy positions within each modality and sum the two losses,
\begin{equation}
\mathcal{L}_{\mathrm{TF}} =
\mathbb{E}\!\left[\sum_{m\in\{v,a\}}
\mathrm{MSE}\bigl(f_\theta^m, C^m-\epsilon^m\bigr)\right].
\label{eq:h3-tf}
\end{equation}

\subsection{Controllable Streaming Speech Generation}
\label{sec:h3-speech}

\begin{figure}[htbp]
    \centering
    \includegraphics[width=\linewidth]{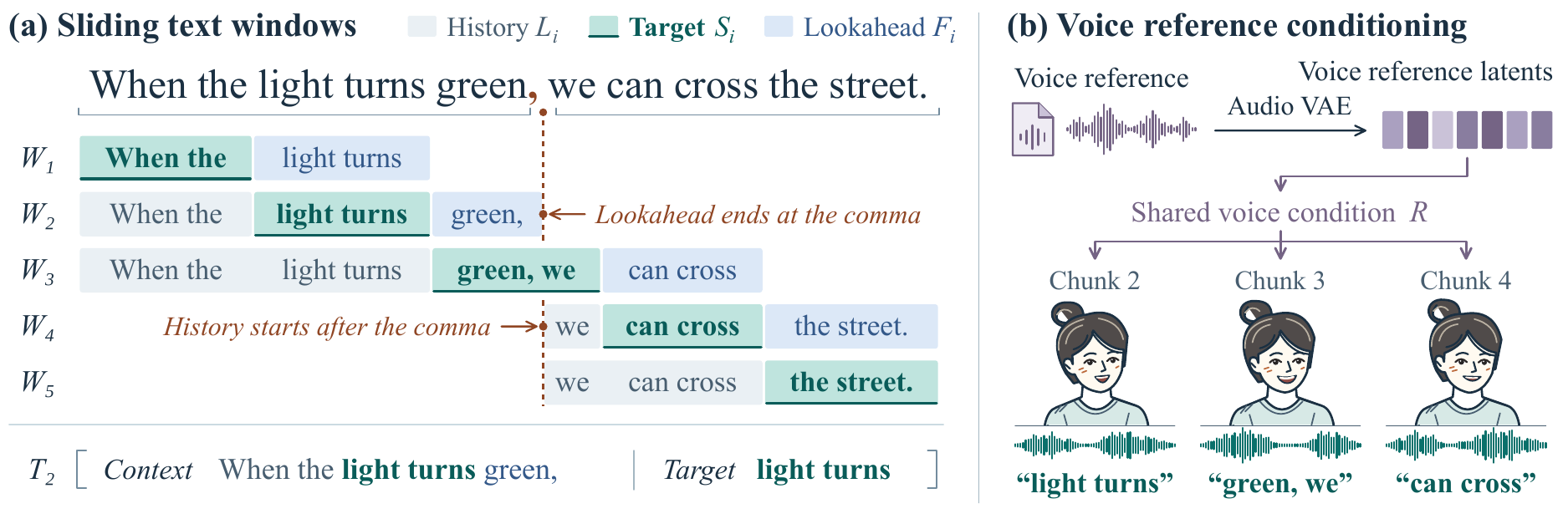}
    \caption{\textbf{Text and voice conditioning for streaming speech generation.}
    (a) A sliding text window $W_i$ provides linguistic context for natural prosody across chunk boundaries. The model speaks only the target words $S_i$.
    (b) All chunks share the same voice reference latents $R$ to maintain a consistent vocal timbre.}
    \label{fig:h3-speech}
\end{figure}

To maintain natural prosody across chunk boundaries and consistent vocal timbre over long sequences, we provide each chunk with contextual text and a shared voice reference (\figref{fig:h3-speech}).

\paragraph{Context-aware speech prompting.}
In streaming generation, fixed-duration chunks may divide a phrase across multiple chunks. The model must determine the rhythm and intonation of the current words before generating the speech that follows. Without sufficient linguistic context, it may introduce unnatural pauses or abrupt changes in intonation at chunk boundaries.

To address this, we assign words to chunks by timestamp and identify clause boundaries from punctuation. For the words $S_i$ in chunk $i$, we form a sliding text window $W_i=L_i\,\Vert\,S_i\,\Vert\,F_i$, where $\Vert$ denotes concatenation. The history $L_i$ contains recent words from the clause in which $S_i$ begins. The lookahead $F_i$ contains the words in the next chunk up to the first clause boundary, if any. It is empty when the next chunk is silent.

We construct $T_i$ with the full text window $W_i$ as context and explicitly instruct the model to speak only $S_i$. This allows the model to plan prosody beyond the current chunk while preserving control over when each word is spoken.

\paragraph{Voice reference conditioning.}
During long sequences, earlier speech gradually falls outside the model's attention window. To maintain a consistent vocal timbre, we encode the voice reference (\secref{sec:h3-voice-references}) once and condition every chunk on the resulting latents $R$ (\figref{fig:h3-speech}(b)). Under the attention mask in \secref{sec:h3-adaptation}, each chunk can attend to $R$, while $R$ attends only to itself. This keeps the reference representation independent of the generated history and allows us to reuse its cached keys and values across chunks.

\subsection{Few-Step Causal ODE Sampling}
\label{sec:h3-ode}

We adopt causal ODE distillation~\citep{zhu2026causal} to enable few-step autoregressive generation.
For chunk $i$, we condition the teacher on the ground-truth history $\mathbf x_{\mathrm{gt}}^{<i}=(C_1,\ldots,C_{i-1})$ from the real dataset. Starting from Gaussian noise $\mathbf x_T^i\sim\mathcal{N}(0,\mathbf{I})$, we solve the teacher's probability flow ODE (PF-ODE)~\citep{song2020score} and store the joint audio--video trajectory $\{\mathbf x_t^i\}_{t\in\mathcal{S}\cup\{0\}}$. Here $\mathcal{S}$ denotes the student's denoising timesteps.

Given a noisy state $\mathbf x_t^i$ at a sampled timestep $t\in\mathcal{S}$, the student $G_\theta$ learns to predict the clean endpoint $\mathbf x_0^i$ of the same teacher trajectory. For a window of $n$ chunks, we minimize
\begin{equation}
\mathcal{L}_{\mathrm{ODE}} =
\mathbb{E}\Biggl[
\sum_{m\in\{v,a\}}\frac{1}{D_m}
\sum_{i=1}^{n}
\Bigl\|
G_\theta^m(\mathbf x_t^i,t\mid \mathbf x_{\mathrm{gt}}^{<i})
-
\mathbf x_0^{i,m}
\Bigr\|_2^2
\Biggr].
\label{eq:h3-ode-distill}
\end{equation}
Here $D_m$ is the total number of latent elements of modality $m$ in the window.

To preserve fine visual detail under a reduced denoising budget, we first merge the few-step Pika H3 Flex weights~\citep{pika2026flex} into the student's base model. We then initialize the adapter from the teacher-forcing and fine-tune it with the objective in \eqref{eq:h3-ode-distill}, keeping the backbone frozen. The distilled student serves as the starting point for long-rollout refinement in \secref{sec:h3-pdmd}.

At inference, we generate each audio-video chunk with a four-step autoregressive sampler, conditioned on the reference image, voice reference, current text instruction, and previously generated chunks. Audio and video are denoised jointly using their respective noise schedules.

\subsection{PDMD with Long Rollouts}
\label{sec:h3-pdmd}

Teacher forcing always supplies a clean history. At inference, a small error in one chunk can become part of the context for subsequent predictions. We expose the model to this feedback during training by combining streaming long tuning~\citep{yang2025longlive} with projected distribution matching distillation (PDMD)~\citep{wang2026pdmd}, an extension of distribution matching distillation~\citep{yin2024one}.

\paragraph{Continuous generation, windowed supervision.}
The student generates a continuous trajectory conditioned on one instruction per chunk. We divide the trajectory into consecutive, non-overlapping windows for supervision. For each window, a frozen teacher and a trainable critic receive a caption summarizing the window and the same reference image and voice reference as the student. At each window boundary, we retain the references and detach the cached keys and values of recent chunks. This allows errors to propagate across windows without backpropagating through the entire trajectory. Only the student is needed at inference.

We sample an exit step from the four-step denoising schedule and share it across all chunks in a window. At each preceding step, we perturb the predicted clean chunk with fresh Gaussian noise at the next noise level. We backpropagate only through the exit prediction. We train the critic by flow matching on detached student samples and randomly select windows for student updates so that supervision can occur at any point in the rollout.

\paragraph{Projected distribution matching.}
For each student update, we add fresh noise to the generated window and feed the same noisy input to the teacher and critic. For each modality, let $x$ denote the student's clean output and let $x_T$ and $x_C$ denote the clean estimates from the teacher and critic. We remove the component of the distribution matching direction $d=x_C-x_T$ along the critic residual $r=x-x_C$,
\begin{equation}
d_{\perp}=d-\frac{\langle d,r\rangle}{\langle r,r\rangle+10^{-8}}r,
\qquad
g=\frac{d_{\perp}}{\max\!\left(\mathrm{mean}(|x-x_T|),10^{-5}\right)}.
\label{eq:h3-pdmd}
\end{equation}
Each inner product spans one full window of a single modality, with both stereo channels included in the audio projection. We regress $x$ toward the stop-gradient target $\mathrm{sg}(x-g)$. We clip the mean squared error for each modality and combine the two losses in a weighted sum. The projection and loss apply only to generated content, leaving both references fixed.

%% file: sections/7_experiments.tex
\section{Experiments}
\label{sec:experiments}

\subsection{Qualitative Results}
\label{sec:qualitative-results}

\begin{figure}[!htbp]
    \centering
    \captionsetup{singlelinecheck=true,justification=centering,skip=4pt}
    \includegraphics[width=\linewidth]{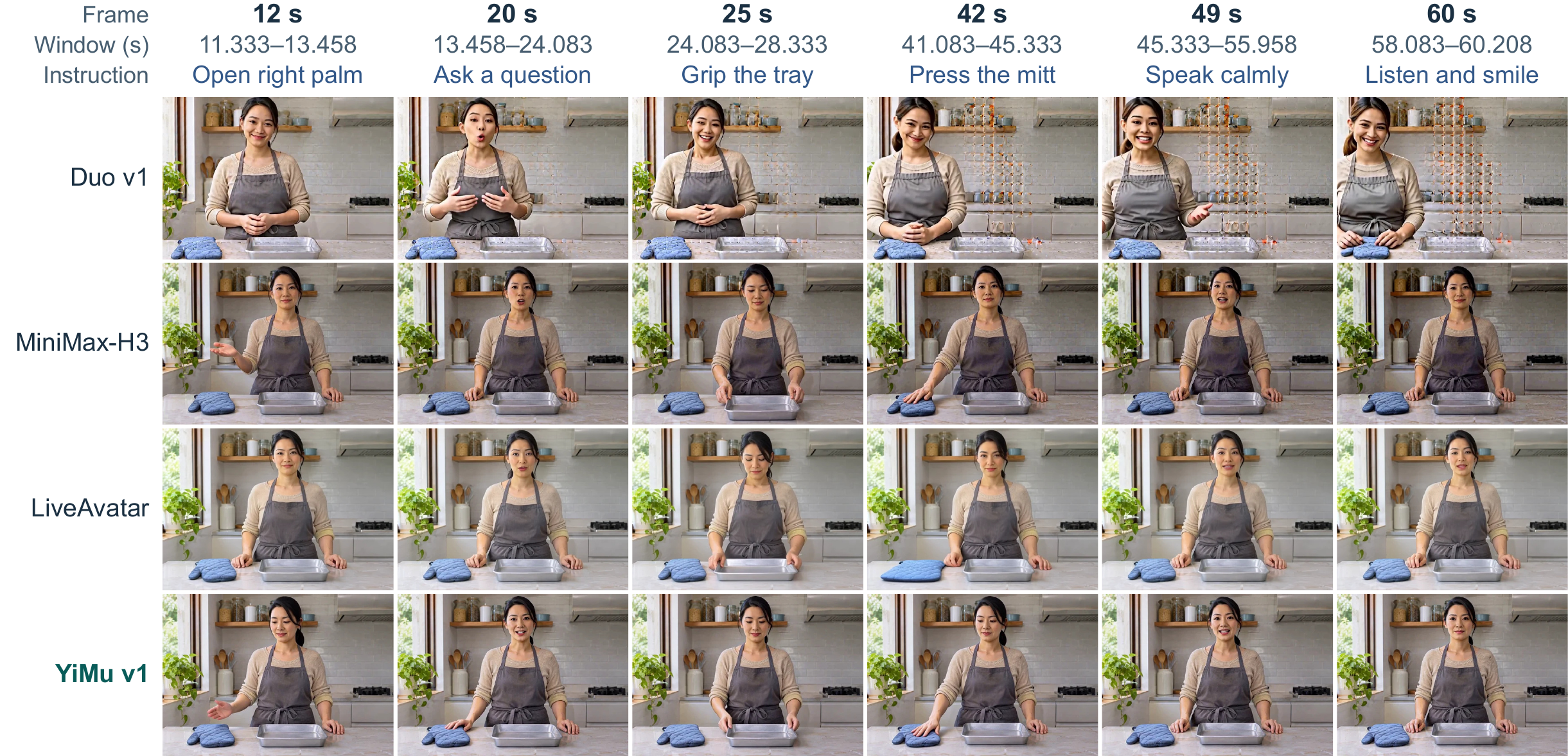}
    \caption{Gripping a baking tray and pressing an oven mitt.}
    \label{fig:qual-s057}
    \par\medskip
    \includegraphics[width=\linewidth]{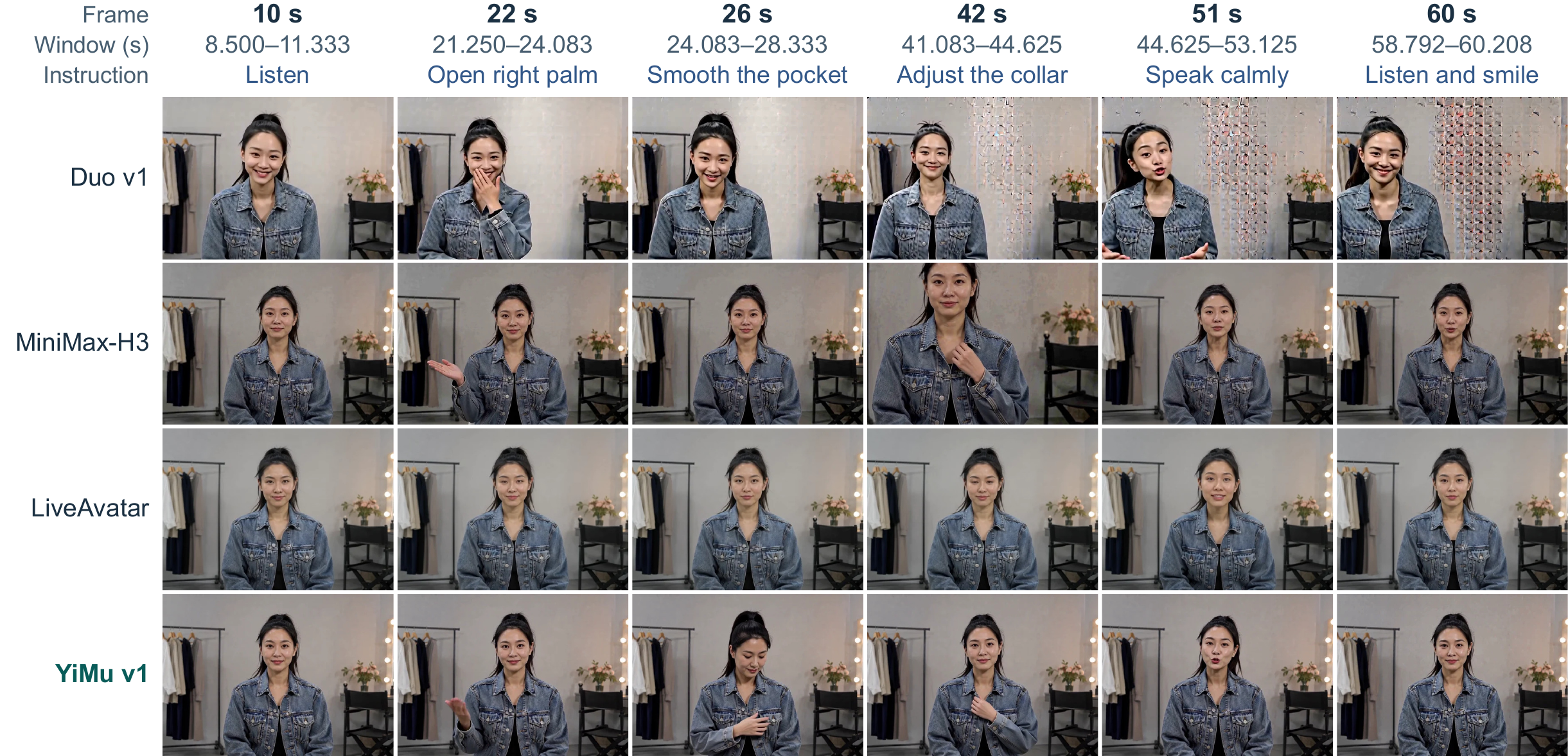}
    \caption{Smoothing a jacket pocket and adjusting the collar.}
    \label{fig:qual-s021}
\end{figure}

\begin{figure}[!p]
    \centering
    \captionsetup{singlelinecheck=true,justification=centering,skip=4pt}
    \includegraphics[width=\linewidth]{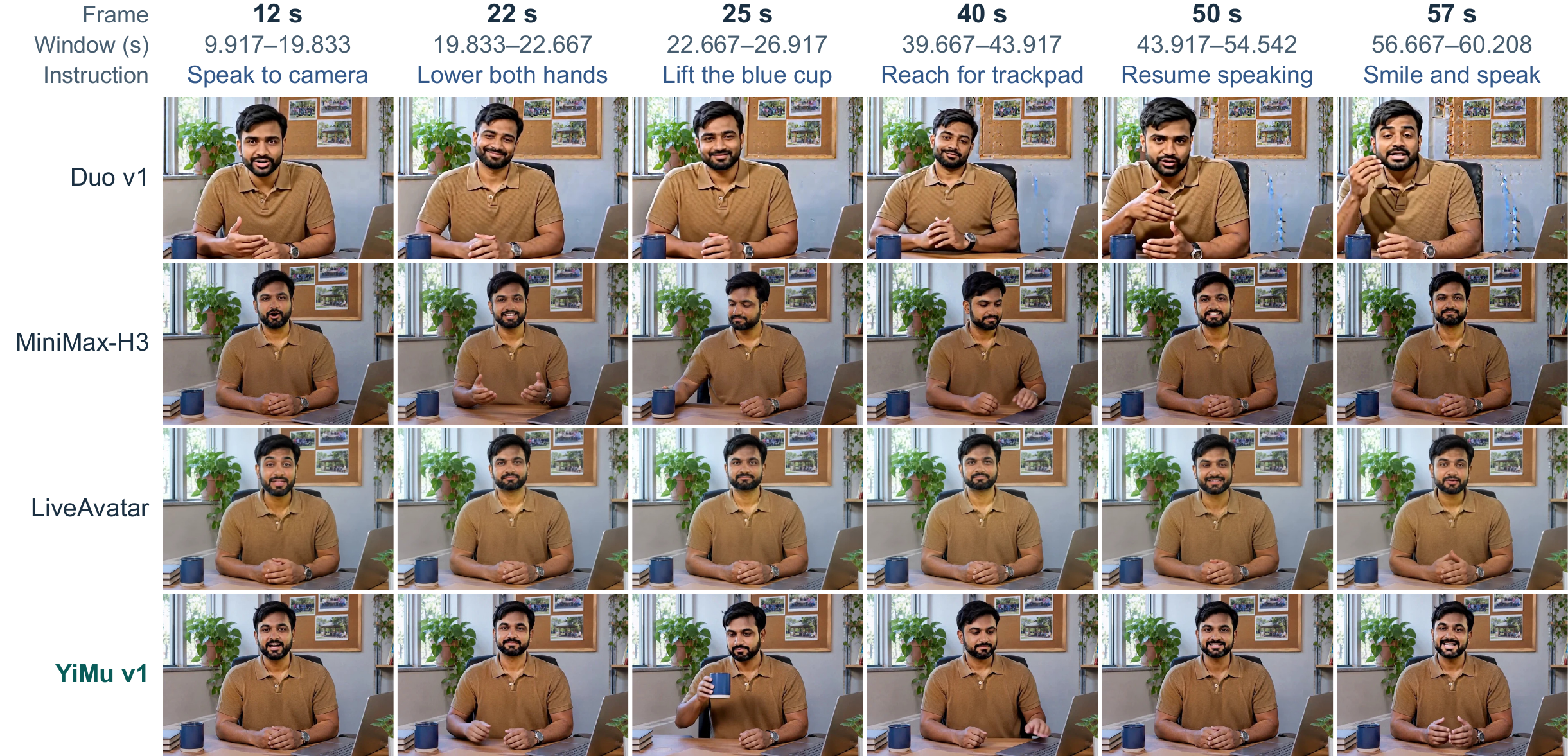}
    \caption{Lifting a blue cup and reaching for a laptop trackpad.}
    \label{fig:qual-s038}
    \par\medskip
    \includegraphics[width=\linewidth]{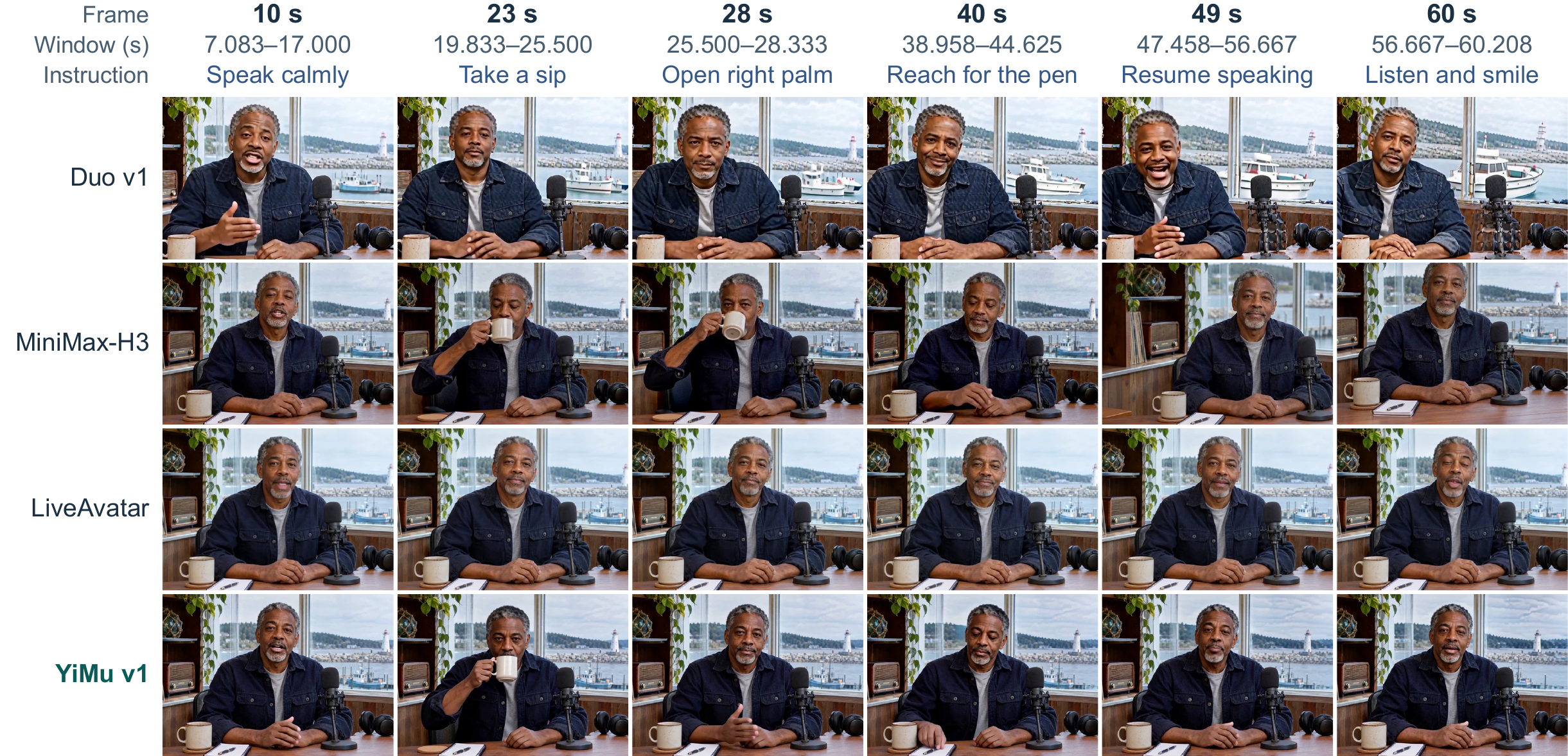}
    \caption{Taking a sip and reaching for a pen beside the microphone.}
    \label{fig:qual-s046}
\end{figure}

\begin{figure}[!p]
    \centering
    \captionsetup{singlelinecheck=true,justification=centering,skip=4pt}
    \includegraphics[width=\linewidth]{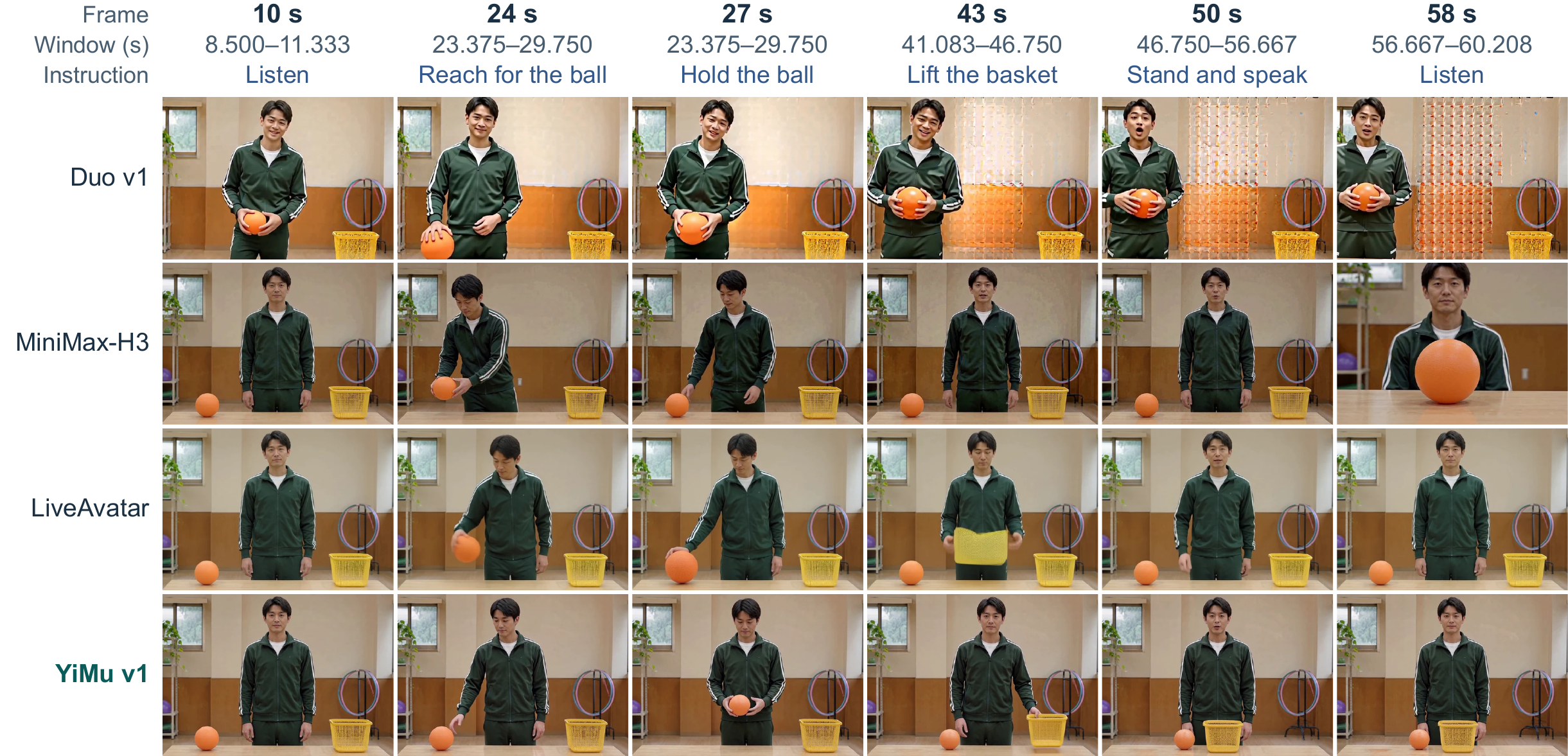}
    \caption{Picking up a ball and then lifting a basket.}
    \label{fig:qual-s005}
    \par\medskip
    \includegraphics[width=\linewidth]{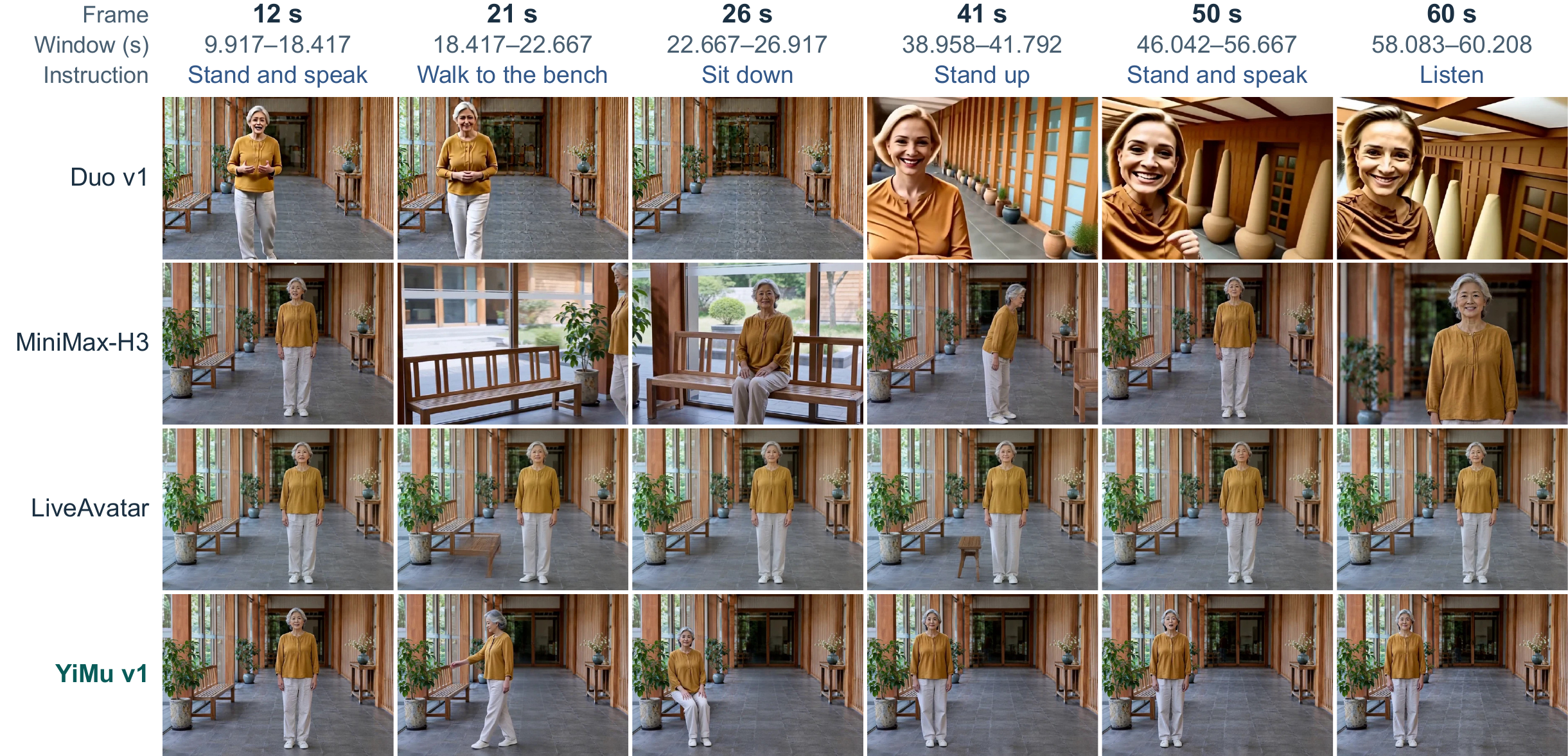}
    \caption{Walking to a bench, sitting down, and standing up again.}
    \label{fig:qual-s034}
\end{figure}

\begin{figure}[!p]
    \centering
    \captionsetup{singlelinecheck=true,justification=centering,skip=4pt}
    \includegraphics[width=\linewidth]{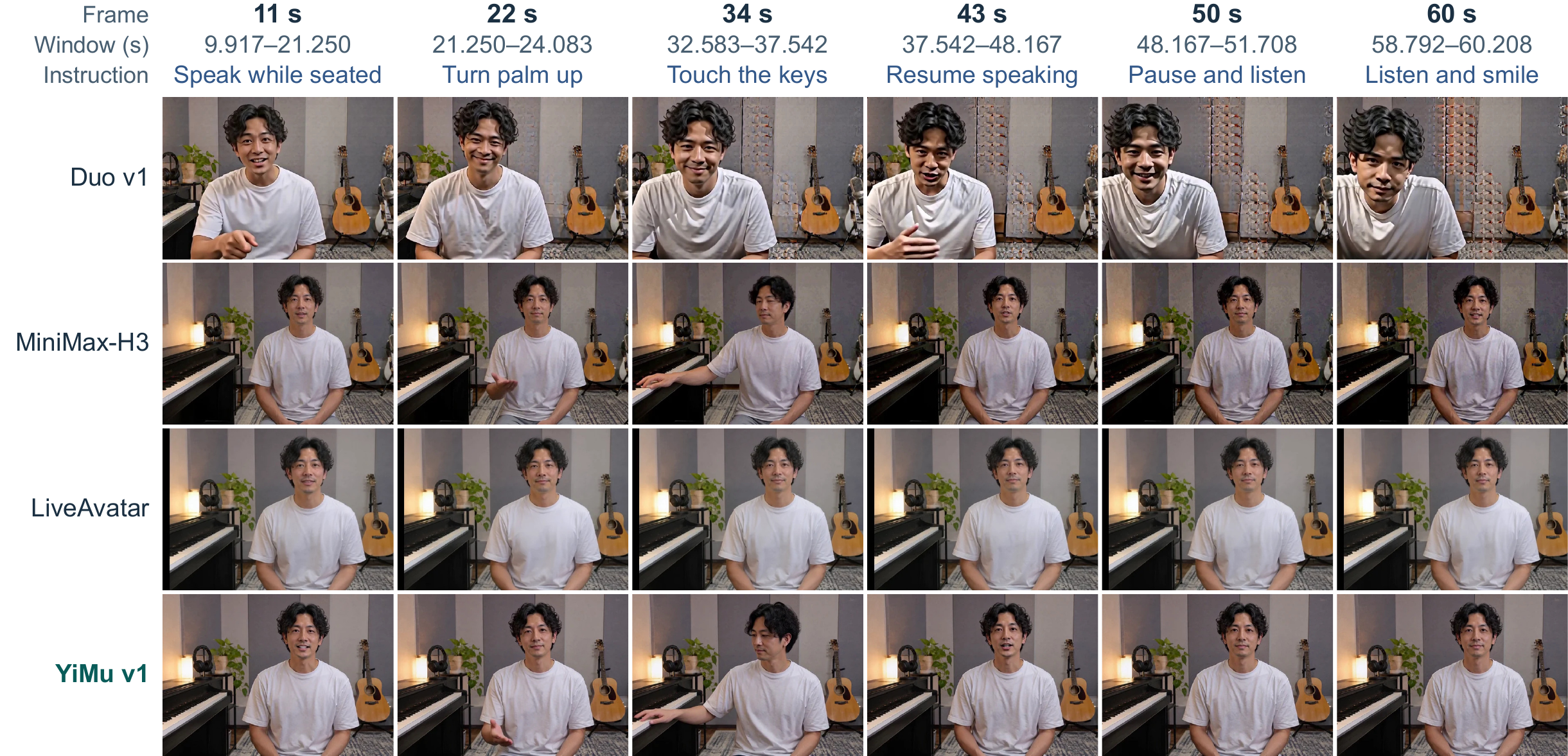}
    \caption{Turning to a piano and resting the fingertips on the keys.}
    \label{fig:qual-s086}
    \par\medskip
    \includegraphics[width=\linewidth]{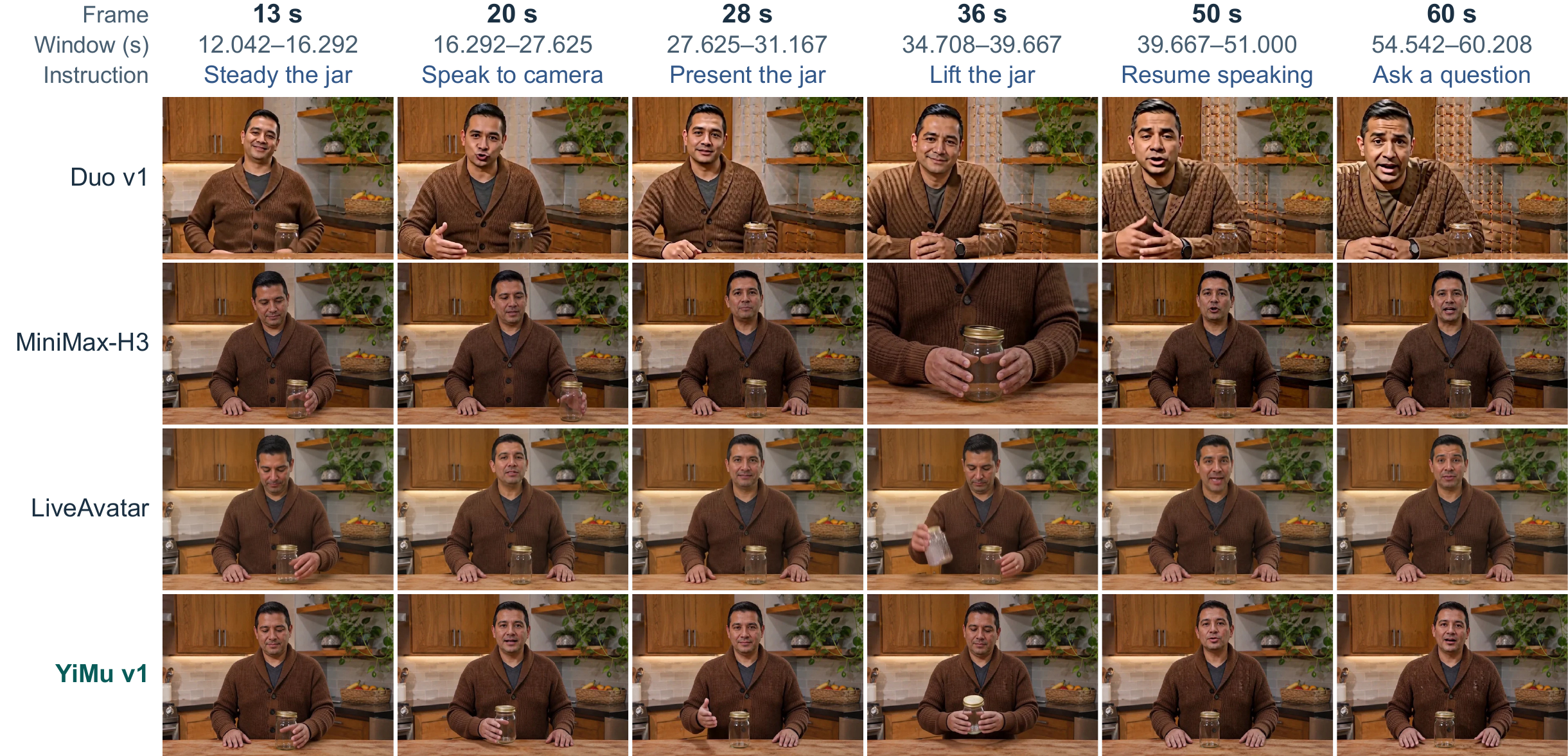}
    \caption{Steadying a glass jar, gesturing toward it, and lifting it with both hands.}
    \label{fig:qual-s040}
\end{figure}

Figures~\ref{fig:qual-s057}--\ref{fig:qual-s040} compare YiMu~v1 with Duo v1, MiniMax-H3, and LiveAvatar on eight selected examples.

\clearpage

\begin{figure}[!htbp]
    \centering
    \captionsetup{singlelinecheck=true,justification=centering,skip=4pt}
    \includegraphics[width=\linewidth]{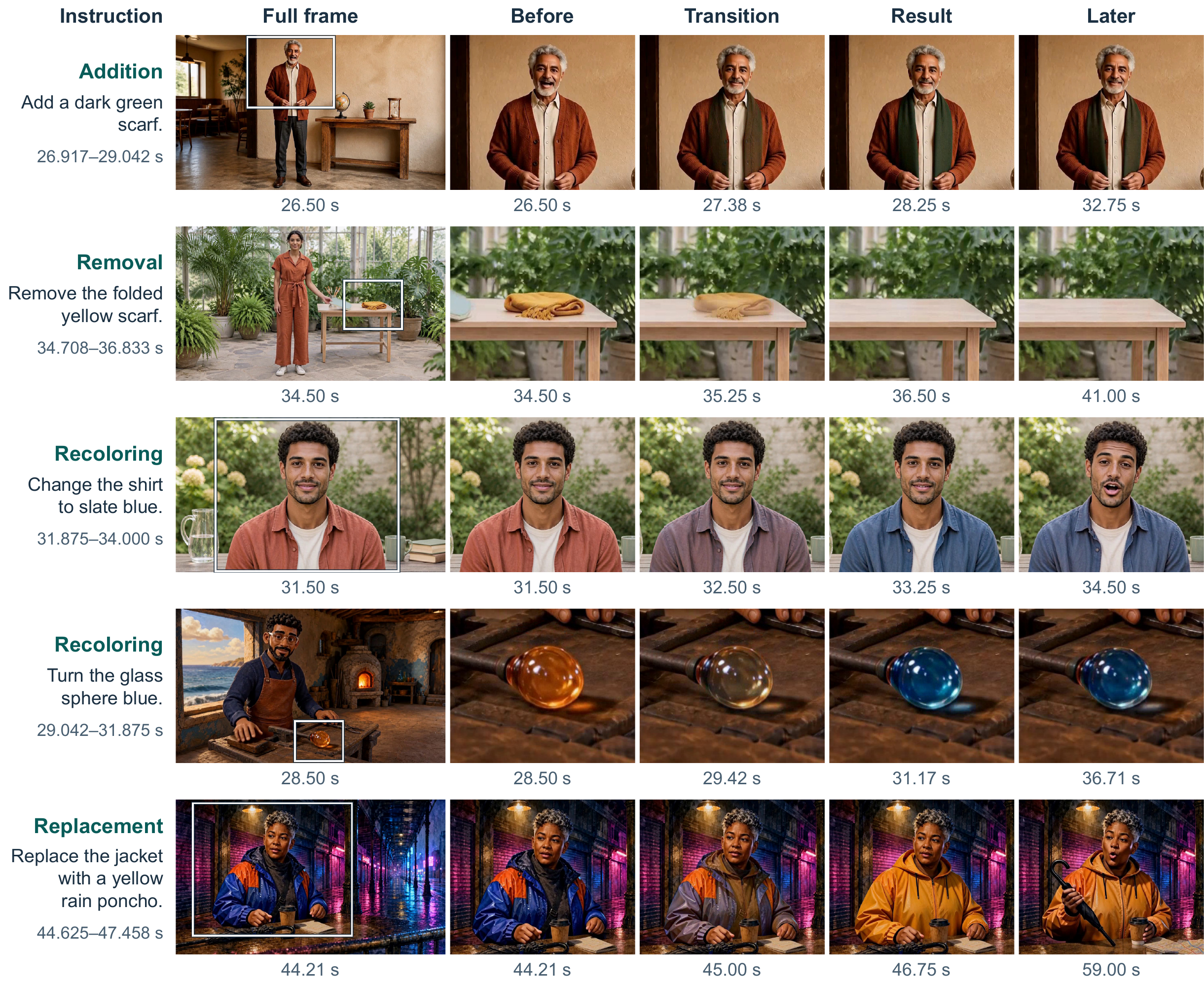}
    \caption{Text-guided editing with YiMu~v1 across visual styles.}
    \label{fig:qual-edits}
\end{figure}

Figure~\ref{fig:qual-edits} shows how YiMu~v1 follows editing instructions in both photorealistic and stylized scenes. The examples include adding and removing a scarf, recoloring a shirt and a glass sphere, and replacing a jacket with a rain poncho.

\subsection{Quantitative Results}
\label{sec:quantitative-results}

\subsubsection{Baselines}
We compare YiMu~v1 with OmniForcing~\citep{su2026omniforcing}, TaoMate~\citep{gan2026taomate}, Duo v1~\citep{cao2026duo}, LiveAvatar~\citep{huang2026live}, and MiniMax-H3 Ref2VA~\citep{h3modelcard}. For each method, we adapt the script to the available inputs and evaluate the generated video against the original timeline. MiniMax-H3 is the most directly comparable baseline because it uses the same conditioning modalities, output resolution, and frame rate as YiMu~v1.

\subsubsection{Benchmark}

\paragraph{Data.}
Table~\ref{tab:avatar-comparison} reports results for 50 scenarios with 28 Chinese and 22 English scripts. These scenarios are designed to cover a broad range of everyday settings and diverse forms of human interaction. Each scenario pairs a $1344\times768$ reference image and a voice reference with a time-stamped script of approximately 60 seconds. Each of the six methods generates one video per scenario, for a total of 300 videos.

Each script contains 9--13 segments. Across the 557 segments, 185 specify speech, 143 listening, 191 physical actions, and 38 simultaneous speech and action. All scripts include speaking, listening, and physical actions. In 25 scenarios, the avatar must also act while speaking.

Actions range from shifts in gaze to gestures and object manipulation. Several scripts test whether the effects of an action persist across conversational turns. In one example, the avatar must slide a book closer, leave it in place while speaking and listening, and then return it to its original position.

\paragraph{Visual aesthetics.}
We sample 16 frames at uniform intervals over the first 60 seconds of each video. We center-crop each frame to an aspect ratio of $7{:}4$, resize it to $672\times384$, and downsample it to $224\times128$. Vertical padding brings the input to $224\times224$ for CLIP ViT-L/14~\citep{radford2021learning}. Following VBench~\citep{huang2024vbench}, we compute the \emph{Aesthetic Score} by averaging the outputs of the LAION aesthetic predictor~\citep{laionaesthetic} over the 16 frames and dividing by 10.

\paragraph{Audio--visual synchronization.}
We adapt four metrics from VABench~\citep{hua2026vabench}. \emph{LipSync} is the mean confidence reported by SyncNet~\citep{chung2016out} over valid four-second windows starting at 8, 28, and 48 seconds. For \emph{Desync}, we average the absolute audio--visual offsets that Synchformer~\citep{iashin2024synchformer} estimates near the beginning and end of each video. Qwen2.5-Omni-7B~\citep{xu2025qwen25omnitechnicalreport} rates audio--visual coherence (\emph{Align}) and how well the audio conveys the mood and supports the narrative (\emph{Express}), each on a five-point scale.

\paragraph{Instruction following.}
For each scenario, \texttt{gpt-6.2-sol}~\citep{openai2026sol} constructs a checklist from the script and reference image. It evaluates all six videos against the same checklist using sampled frames and time-stamped speech transcripts from \texttt{gemini-3.1-pro-preview}~\citep{deepmind2026gemini}.

The \emph{Instruction Following} score measures adherence to the full script on a 0--100 scale. \emph{Segment Completion} assesses whether the avatar performs the requested behaviors and reaches the specified state by the end of each segment.

\paragraph{Temporal consistency.}
\emph{Post-Action Stability} assesses visual artifacts and unintended state changes for up to three seconds after each scheduled action window. \emph{Long-Horizon Preservation} compares the first six seconds of the video with the final 60\% to assess whether the avatar retains its identity, the scene layout remains consistent, and the effects of earlier actions persist as specified.

\input{tables/main_results}

\subsubsection{Results}
\paragraph{Instruction following.}
Across the 50 scenarios, YiMu~v1 achieves the highest Instruction Following score (\textbf{78.98}), 2.42 points above MiniMax-H3 (76.56). The two models obtain similar Segment Completion scores (65.54 vs.\ 64.70). YiMu~v1 follows the scripted dialogue more closely (Audio Alignment, 93.63 vs.\ 78.23), while MiniMax-H3 initiates actions closer to their scheduled times (Temporal Grounding, 60.49 vs.\ 46.17).

\paragraph{Temporal consistency.}
YiMu~v1 scores 94.67 on Post-Action Stability and 94.87 on Long-Horizon Preservation, compared with 92.97 and 86.39 for MiniMax-H3. On Long-Horizon Preservation, YiMu~v1 outperforms MiniMax-H3 in 24 scenarios, ties in 20, and scores lower in six. LiveAvatar is the closest baseline on this metric at 94.21.

\paragraph{Visual aesthetics and audio--visual synchronization.}
Among the six methods, YiMu~v1 has the highest Aesthetic Score (0.5363) and LipSync confidence (4.9944). The mean absolute audio--visual offset is 14\,ms for YiMu~v1 and 62\, ms for MiniMax-H3. Both models score 5.00 on Align and 4.00 on Express.

\subsection{User Study}
\label{sec:user-study}

\paragraph{Pairwise comparisons.}
We used the same 50 scenarios as in Table~\ref{tab:avatar-comparison} to compare YiMu~v1 with each of the five baselines. For each pair, viewers saw the reference image and the time-stamped script alongside two synchronized videos. The interface highlighted the current script segment, hid model names, and randomly assigned the videos to A and B. Both videos started muted. Viewers could listen to either soundtrack separately.

We asked viewers which video was better overall, considering identity consistency, adherence to the specified actions, naturalness of motion, visual quality, and stability over time. They could choose A or B, declare a tie, or skip the pair. The system prioritized pairs each viewer had yet to see and allowed viewers to stop at any time.

\begin{figure}[htbp]
    \centering
    \includegraphics[width=\linewidth]{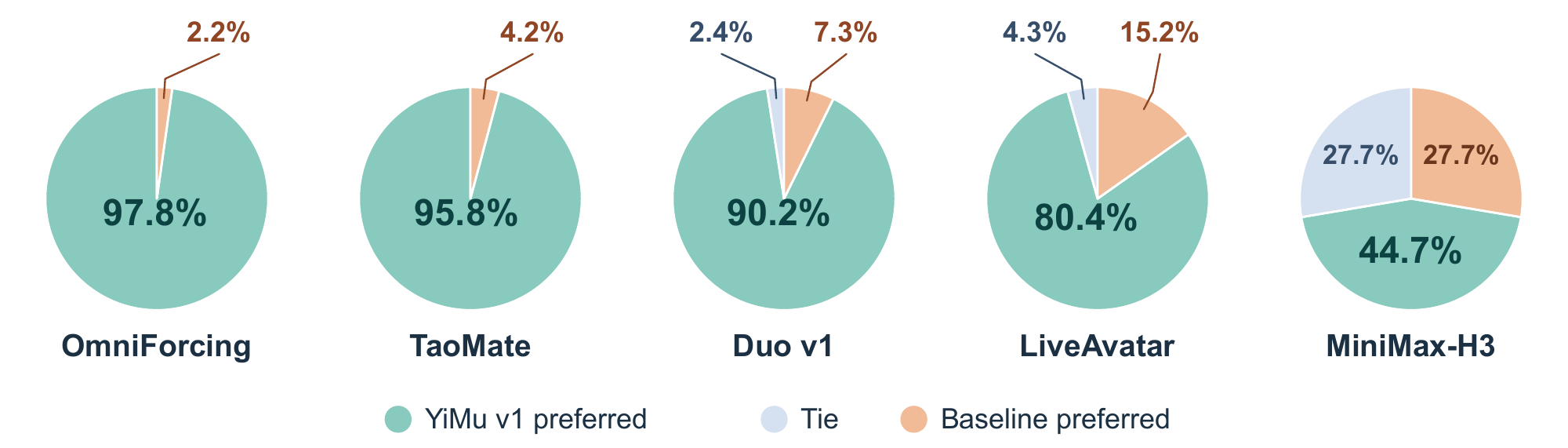}
    \caption{\textbf{Pairwise preferences across 50 scenarios.} Each pie compares YiMu~v1 with the named baseline. Each judgment counts once. We include ties and exclude skipped and unanswered pairs. Percentages may not sum to 100\% due to rounding.}
    \label{fig:avatar-user-study}
\end{figure}

\paragraph{Human preferences.}
Across multiple anonymous browser sessions, viewers judged the 250 possible scenario--baseline pairs. For four of the five baselines, the share of judgments favoring YiMu~v1 ranged from 80.4\% against LiveAvatar to 97.8\% against OmniForcing (\figref{fig:avatar-user-study}). The closest comparison was with MiniMax-H3. Viewers chose YiMu~v1 in 44.7\% of cases, chose MiniMax-H3 in 27.7\%, and reported a tie in 27.7\%.

\input{sections/speech_accuracy}

\subsection{Implementation Details}
\label{sec:implementation-details}
\paragraph{Training.}

We initialize the student adapters with the weights learned during teacher forcing and perform causal ODE distillation as described in \secref{sec:h3-ode}. The resulting four-step student initializes projected distribution matching distillation (PDMD)~\citep{wang2026pdmd}, during which we keep the MiniMax-H3 Ref2VA teacher frozen.

For both the student and the critic, we set the LoRA rank and scaling parameter to 384. We apply LoRA to the query, key, value, and output projections in the attention layers and to the input and output projections in the feed-forward layers.

We use AdamW~\citep{loshchilov2017decoupled} with $(\beta_1,\beta_2)=(0,0.9)$ and separate fixed learning rates for the student and critic. Training runs in BF16 with eight-way sequence parallelism.

We train on 17-frame chunks at $1344\times768$. During long rollouts, the student uses a four-step stochastic denoising schedule and carries recent audiovisual context across supervision windows.

For evaluation, we use the distilled student's weights directly, without exponential moving average (EMA) smoothing.

\paragraph{YiMu~v1 inference.}
We use four stochastic denoising steps per chunk.

For each of the 50 minute-long scenarios, we generate 85 chunks of 17 frames each (1,445 frames at $1344\times768$ and 24\, fps).

We condition each chunk on recent audio and video through a sliding key--value (KV) cache~\citep{li2024survey}.

We fix the random seed at 42 for all YiMu~v1 evaluations.

\paragraph{Baseline configurations.}
Table~\ref{tab:avatar-inference} summarizes the inputs and inference settings for each method.

\begin{itemize}
    \item \textbf{OmniForcing}~\citep{su2026omniforcing}. We group the chunk-level instructions into 12 prompt windows and run the distilled causal LTX-2 model~\citep{hacohen2026ltx} with four denoising steps. The model generates continuous audio and video at $768\times512$ and 24\, fps.
    \item \textbf{TaoMate}~\citep{gan2026taomate}. We divide the script into 12 streaming windows that cover 84 of the 85 source chunks. TaoMate uses three denoising steps and generates video at $768\times512$ and 24\, fps.
    \item \textbf{Duo v1}~\citep{cao2026duo}. We condition the distilled Duo-1.0 model on the reference image, a scene description, and scripted cues for speaking and waiting. This configuration uses neither the chunk-level action descriptions nor the voice reference. We use four sampling steps to generate video at $768\times576$ and 24\, fps.
    \item \textbf{LiveAvatar}~\citep{huang2026live}. We synthesize speech from the time-stamped dialogue and supply it along with the reference image and clip-level prompts. LiveAvatar streams 48-frame clips at $704\times384$ and 25\, fps using four sampling steps.
    \item \textbf{MiniMax-H3 Ref2VA}~\citep{h3modelcard}. We generate seven 226-frame segments with 50 sampling steps per segment. Consecutive segments overlap by 22 frames. We merge the segments and trim the result to 1,445 frames at $1344\times768$ and 24\, fps.
\end{itemize}
The methods differ in architecture, output resolution, and the number of frames generated per sampling step. Step counts alone therefore cannot establish an end-to-end speedup.

\begin{table*}[t]
\centering

\setlength{\tabcolsep}{5.5pt}
\renewcommand{\arraystretch}{1.15}

\resizebox{\textwidth}{!}{%
\begin{tabular}{@{}llclcc@{}}
\toprule

\textbf{Method}
& \textbf{Conditioning Inputs}
& \textbf{Steps}
& \textbf{Generation Strategy}
& \textbf{Resolution}
& \textbf{FPS} \\

\midrule

OmniForcing
& Text
& 4
& 12 prompt windows
& $768\times512$
& 24 \\

TaoMate
& Text
& 3
& 12 streaming windows
& $768\times512$
& 24 \\

Duo v1
& Image, description, speech/wait cues
& 4
& 85 chunks $\times$ 17 frames
& $768\times576$
& 24 \\

LiveAvatar
& Image, text, driving audio
& 4
& 32 clips $\times$ 48 frames
& $704\times384$
& 25 \\

MiniMax-H3 Ref2VA
& Image, text, voice reference
& 50
& 7 overlapping segments
& $1344\times768$
& 24 \\

\midrule

\rowcolor{avatarlight}
\textbf{\textcolor{avatarDeep}{YiMu~v1 (Ours)}}
& Image, text, voice reference
& \textbf{4}
& 85 autoregressive chunks
& $1344\times768$
& 24 \\

\bottomrule
\end{tabular}%
}

\caption{
Inference settings for the six methods. Resolution and frame rate refer to the generated videos before preprocessing for evaluation. The Steps column gives the number of denoising steps in each method's sampling schedule.
}

\label{tab:avatar-inference}
\end{table*}

\section{Deployment}
\label{sec:deployment}

\paragraph{Real-time dialogue and audiovisual rendering.}
The user selects a reference image and a voice reference (\figref{fig:avatar-teaser}). A real-time large language model (LLM) generates a reply from the typed or transcribed question and the dialogue history. We run Kokoro~\citep{nayak2025kokoro} on the CPU once per complete reply to estimate word timings and assign words and pauses to successive 17-frame chunks on a shared timeline (\secref{sec:h3-speech}). YiMu~v1 jointly generates speech in the selected voice and the corresponding facial and body motion.

\paragraph{Online control.}
We schedule gestures and edits at chunk boundaries based on the current playback position. Gestures can accompany speech or occur in silence. We play audio only during scheduled speech intervals. Between turns, we limit how far ahead we generate idle motion so the next reply can start promptly from the last generated pose.

\paragraph{Parallel inference.}
At 24~fps, each chunk spans approximately 708~ms. We denoise each chunk in four steps without classifier-free guidance~\citep{ho2022classifier}. The diffusion transformer uses eight-way Ulysses sequence parallelism~\citep{jacobs2023deepspeed}, while the text encoder uses tensor parallelism~\citep{shoeybi2019megatron}. We fuse the query, key, and value projections and use FP8~\citep{micikevicius2022fp8} for linear projections and communication between devices. We compute attention in BF16 with FlashAttention-3~\citep{shah2024flashattention}. We decode video frames in parallel across devices and pair them with audio samples from the same interval. The renderer streams $1344\times768$ video at 24~fps with a TTFT of $900$~ms.

%% file: tables/main_results.tex
\definecolor{avatarblue}{HTML}{24658A}
\definecolor{avatarpurple}{HTML}{7653A2}
\definecolor{avatargray}{HTML}{E9E9E9}
\colorlet{avatarlight}{avatarTint}
\newcommand{\AvatarNA}{\textendash}

\providecolor{avatarlight}{RGB}{232,242,252}

\begin{table*}[t]
\centering
\setlength{\tabcolsep}{5.5pt}
\renewcommand{\arraystretch}{1.15}
\resizebox{\textwidth}{!}{%
\begin{tabular}{@{}lccccccccc@{}}
\toprule
\multirow[c]{3}{*}[-0.55ex]{\textbf{Method}}
& \multirow[c]{3}{*}[-0.55ex]{%
\begin{tabular}[c]{@{}c@{}}
Aesthetic\\
Score $\uparrow$
\end{tabular}}
& \multicolumn{4}{c}{\textbf{Audio--Visual Synchronization}}
& \multicolumn{2}{c}{\textbf{Temporal Consistency}}
& \multirow[c]{3}{*}[-0.55ex]{%
\begin{tabular}[c]{@{}c@{}}
Segment\\
Completion $\uparrow$
\end{tabular}}
& \multirow[c]{3}{*}[-0.55ex]{%
\begin{tabular}[c]{@{}c@{}}
Instruction\\
Following $\uparrow$
\end{tabular}} \\
\cmidrule(lr){3-6}
\cmidrule(lr){7-8}
& &
\multirow[c]{2}{*}{LipSync $\uparrow$}
& \multirow[c]{2}{*}{Desync $\downarrow$}
& \multirow[c]{2}{*}{Align $\uparrow$}
& \multirow[c]{2}{*}{Express $\uparrow$}
& Post-Action
& Long-Horizon
& & \\
& & & & & &
Stability $\uparrow$
& Preservation $\uparrow$
& & \\

\midrule
OmniForcing~\citep{su2026omniforcing}
& 0.4411
& 0.8431 & 0.976 & 2.62 & 3.80
& 36.25 & 26.60 & 33.76 & 26.38 \\
TaoMate~\citep{gan2026taomate}
& 0.5309
& 3.9306 & 0.106 & 4.96 & \textbf{4.00}
& 60.00 & 93.89 & 55.30 & 50.65 \\
Duo v1~\citep{cao2026duo}
& 0.4637
& 3.7874 & 0.142 & 4.20 & 3.98
& 70.08 & 57.89 & 43.25 & 54.26 \\
LiveAvatar~\citep{huang2026live}
& 0.5200
& 3.3380 & 0.324 & 4.92 & \textbf{4.00}
& 80.81 & 94.21 & 56.64 & 69.64 \\
MiniMax-H3 Ref2VA~\citep{h3modelcard}
& 0.5172
& 4.8953 & 0.062 & \textbf{5.00} & \textbf{4.00}
& 92.97 & 86.39 & 64.70 & 76.56 \\
\midrule
\rowcolor{avatarlight}
\textbf{\textcolor{avatarDeep}{YiMu~v1 (Ours)}}
& \textbf{0.5363}
& \textbf{4.9944}
& \textbf{0.014}
& \textbf{5.00}
& \textbf{4.00}
& \textbf{94.67}
& \textbf{94.87}
& \textbf{65.54}
& \textbf{78.98} \\

\bottomrule
\end{tabular}%
}

\caption{Quantitative comparison on 50 scenarios. Arrows indicate the preferred direction. Best scores are in \textbf{bold}.}
\label{tab:avatar-comparison}

\vspace{2pt}
\begin{minipage}{\textwidth}
\end{minipage}

\end{table*}

%% file: sections/speech_accuracy.tex
\subsection{Spoken Content Fidelity}
\label{sec:spoken-content-fidelity}

\begin{figure}[!htbp]
    \centering
    \includegraphics[width=\linewidth]{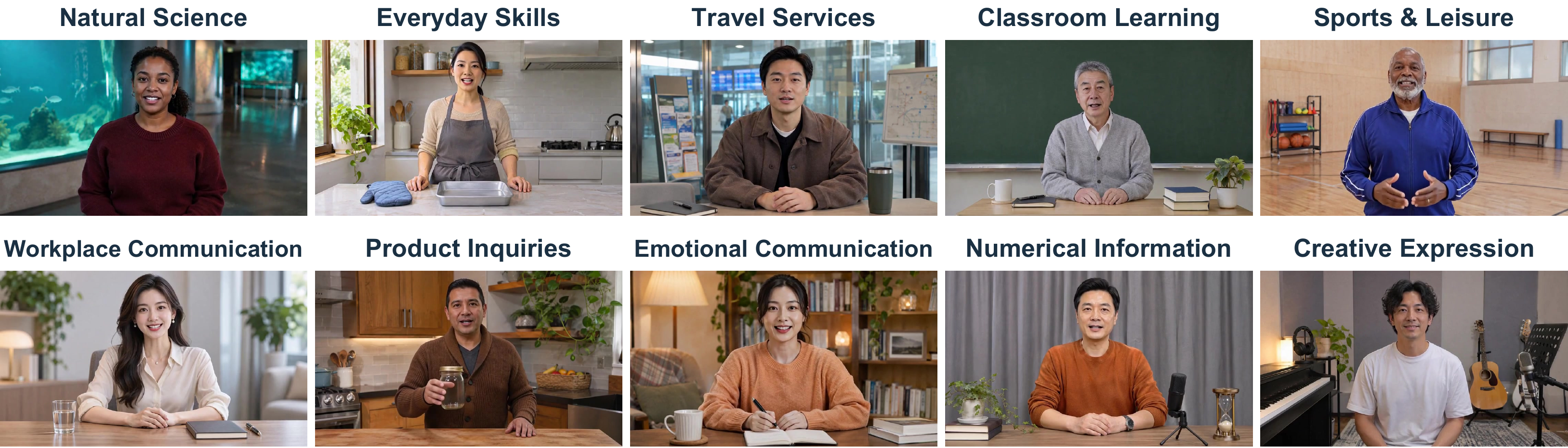}
    \captionsetup{skip=4pt}
    \caption{\textbf{Ten evaluation domains.} Sample frames generated by YiMu~v1.}
    \label{fig:speech-coverage}
\end{figure}

\paragraph{Evaluation protocol.}
To evaluate how accurately YiMu~v1 reproduces the specified dialogue, we construct a benchmark of 100 target utterances generated by \mbox{Qwen3-1.7B}~\citep{yang2025qwen3}. The benchmark covers ten domains representative of common avatar applications, ranging from education and business communication to travel services, product inquiries, and emotional support (\figref{fig:speech-coverage}).

\paragraph{Experimental design.}
We evaluate speech fidelity at different stages of training. We first adapt the model for causal generation with teacher forcing (\secref{sec:h3-adaptation}), then apply causal ODE distillation (\secref{sec:h3-ode}) and refine the resulting student with PDMD on long rollouts (\secref{sec:h3-pdmd}). We compare the teacher forcing model with YiMu~v1 to examine how distillation and subsequent refinement affect speech fidelity. To examine whether improvements in visual generation also benefit speech fidelity, we evaluate YiMu~v1 with and without visual prompt refinement during training.

\paragraph{Metric.}
We transcribe the generated speech using SenseVoice~\citep{an2024funaudiollm} and align each normalized transcript with its target utterance using character-level edit distance. Characters with identical pronunciation and tone are treated as matches. We define spoken content fidelity as the complement of the character error rate (CER), expressed as a percentage.
\begin{equation}
    \mathrm{Fidelity} = 100 \times \left(1 - \frac{N_{\mathrm{sub}}+N_{\mathrm{del}}+N_{\mathrm{ins}}}{N_{\mathrm{ref}}}\right),
    \label{eq:speech-fidelity}
\end{equation}
where $N_{\mathrm{sub}}$, $N_{\mathrm{del}}$, and $N_{\mathrm{ins}}$ denote the total numbers of substitutions, deletions, and insertions, respectively, and $N_{\mathrm{ref}}$ is the total number of characters in the target utterances.

\input{tables/speech_results}

We summarize the main findings from \tabref{tab:speech-accuracy} and discuss their implications for training.
\begin{itemize}
    \setlength{\itemsep}{3pt}
    \setlength{\parsep}{0pt}
    \item[$\bullet$] \textbf{Speech fidelity.}
    YiMu v1 achieves high fidelity in reproducing the specified speech content.
    \item[$\bullet$] \textbf{Audiovisual coupling.}
    YiMu~v1 achieves higher speech fidelity with refined visual prompts, suggesting that improvements in visual conditioning can also benefit speech generation.
    \item[$\bullet$] \textbf{Training data diversity.}
    Training on speech that spans a wide range of speaking rates and vocal timbres may improve speech fidelity across diverse speakers and speaking styles.
\end{itemize}

%% file: tables/speech_results.tex
\begin{table}[!htbp]
\centering
\setlength{\tabcolsep}{7.5pt}
\renewcommand{\arraystretch}{1.15}
\resizebox{\textwidth}{!}{%
\begin{tabular}{lccccc}
\toprule
\multirow{2}{*}{\textbf{Method}}
& \multirow{2}{*}{\textbf{Denoising Steps}}
& \multicolumn{3}{c}{\textbf{Character Error Rates (\%)}}
& \multirow{2}{*}{\textbf{Fidelity} $\uparrow$} \\
\cmidrule(lr){3-5}
& & Substitution $\downarrow$ & Deletion $\downarrow$ & Insertion $\downarrow$ & \\
\midrule
Teacher forcing model & 50 & 0.73 & \textbf{0.28} & 0.37 & 98.62 \\
YiMu~v1 w/o visual prompt refinement & 4  & 0.28 & 0.93 & \textbf{0.00} & 98.78 \\
\midrule
\rowcolor{avatarTint}
\textbf{\textcolor{avatarDeep}{YiMu~v1 (Ours)}} & 4 & \textbf{0.16} & 0.37 & 0.08 & \textbf{99.39} \\
\bottomrule
\end{tabular}%
}
\caption{\textbf{Spoken content fidelity.} Comparison across ten application domains.}
\label{tab:speech-accuracy}
\end{table}

%% file: sections/6_conclusion.tex
\section{Conclusion}
\label{sec:conclusion}

We presented \textbf{YiMu~v1}, the first model in the YiMu family. It generates avatar video and speech jointly in real time from a reference image, a voice reference, and a stream of text instructions. We adapt a bidirectional video model to causal generation, distill it into a four-step sampler, and refine the student on long rollouts. The resulting model supports spoken dialogue, body motion, object interaction, and live editing within a single continuous stream. It streams $1344\times768$ video at 24~fps. Our experiments demonstrate these capabilities across minute-long scripted interactions and text-guided editing examples.

Occasionally, an edited object or attribute reverts to its original state. We plan to improve consistency across successive edits and extend the YiMu family to camera-controlled video generation and action-conditioned world models in the future.

%% file: sections/appendix.tex
\vspace{0.1in}

\phantomsection\addcontentsline{toc}{section}{Authors and Affiliations}\section*{Authors and Affiliations}
\label{app:contributors}
\input{sections/title_contributors}

%% file: sections/title_contributors.tex
\par\begingroup
\setlength{\parskip}{0pt}%
\setlength{\parindent}{0pt}%
\vspace{0.9em}%
{\color{selfevolagent_dark!25!papercolor}\hrule height 0.45pt}%
\vspace{0.85em}%
\fontsize{9pt}{12.5pt}\selectfont
\newcommand{\frontRole}[2]{%
  \par\noindent\hangindent=0.186\linewidth\hangafter=1%
  \makebox[0.186\linewidth][l]{\sffamily\bfseries\color{selfevolagent_dark!77!black}#1}%
  #2\par\vspace{0.32em}%
}
{\raggedright
\frontRole{Project Sponsors}{\mbox{Rui Liu$^1$}, \mbox{Long Chen$^2$}}
\frontRole{Project Leader}{\mbox{Yuhao Liu$^1$}}
\frontRole{Core Contributors}{\mbox{Yanghao Wang$^{1,2}$}, \mbox{Hongrui Wang$^{1,2}$}, \mbox{Dong Liang$^{1}$}, \mbox{Yiling Kuang$^{1,3}$}, \mbox{Bowen Dong$^{1}$}, \mbox{Rongjin Guo$^{1,4}$}, \mbox{Leung Ka Chun$^{1}$}, \mbox{Yunqiao Yang$^{1,3}$}, \mbox{Jiale Yuan$^{1,3}$}, \mbox{Yuhao Liu$^{1}$}}
\frontRole{Contributors}{\mbox{Huankang Guan$^{1}$}, \mbox{Yuyang He$^{1}$}, \mbox{Xinyu Fu$^1$}, \mbox{Yang Bo$^{1}$}, \mbox{Tianyu Huang$^{1}$}, \newline \mbox{Kien T. Pham$^{1,2}$}, \mbox{Chenyang Lei$^1$}, \mbox{Suiyun Zhang$^1$}
}
\frontRole{Correspondence}{\mbox{Yuhao Liu$^1$}, \mbox{Rui Liu$^1$}, \mbox{Long Chen$^2$}}
}
\vspace{0.45em}%
{\fontsize{9pt}{11.7pt}\selectfont\centering
$^{1}$\,Huawei Research\qquad
$^{2}$\,HKUST\qquad
$^{3}$\,CUHK\qquad $^{4}$\,CityUHK\par
}
\endgroup